\ifdefined\XeTeXversion
  \RequirePackage[T1]{fontenc}
\fi
\documentclass[journal]{IEEEtran}
\usepackage{cite}
\usepackage{amsmath,amssymb,amsfonts,bm}
\usepackage{graphicx}
\usepackage{booktabs}
\usepackage{url}
\usepackage[hidelinks]{hyperref}
\begin{document}
\title{Parallax: Monocular Depth Estimation with Decoder-Conditioned Scale-Space Detail Attention}
\author{Lovejeet Matharu}
\maketitle

\begin{abstract}
Monocular depth estimation aims to recover the spatial structure of a scene from a single RGB image. Changes in lighting, weather, and surface appearance can make the same geometry look very different. In this paper, I introduce Parallax, a model for monocular relative depth estimation across diverse indoor and outdoor environments. Parallax integrates intermediate features from a frozen DINOv2 transformer at four levels of a convolutional encoder. I propose scale-space detail attention (SSDA), a mechanism that uses decoder context to select among several spatial scales at each skip connection. This design allows the decoder to draw on scene context when reconstructing fine structures and object boundaries. Training combined measured depth, synthetic geometry, and teacher-generated targets for real photographs, with over nine million images across development stages. The objective combines masked absolute error, depth-gradient matching, and structural similarity. In qualitative tests during development, Parallax produced coherent depth maps for daytime and nighttime scenes, including photographs taken in rain. Predictions placed the sky behind foreground objects and distinguished the outlines of glass and reflective surfaces. These observations illustrate how scene layout and local detail can be recovered together under varied imaging conditions.
\end{abstract}


\section{Introduction}
A road can look very different in daylight, at night, and after rain. Lane markings fade in low light, headlights introduce bright reflections, and wet pavement can mirror buildings or the sky. Yet the spatial relationships that matter for depth estimation remain the same. A nearby vehicle still lies in front of the buildings, and the road still recedes toward the horizon. A general-purpose monocular depth model should preserve these relationships as the appearance of the scene changes.

The problem extends beyond changes in illumination. Indoors, a glass door may reveal a room behind it while reflecting objects in front of it. Outdoors, a region of sky may offer almost no texture from which to infer distance. In both cases, local appearance alone provides an ambiguous depth cue. The surrounding scene can help determine which surfaces are in front, which are farther away, and where one ends and another begins. A single relative-depth score per pixel can represent a chosen surface, but it cannot describe every layer visible through glass.

Parallax estimates relative depth from one RGB photograph. Its goal is to recover the broad layout of a scene, the ordering of objects within it, and the fine structures that separate them. These properties matter at different scales. A depth-based view shift depends on the ordering of entire surfaces, whereas blurring the background can reveal even a small displacement of an object contour. For a vertical depth step of height $\Delta$ spanning the full height of an image of width $W$, a horizontal displacement of $k$ pixels contributes $|k|\Delta/W$ to the mean absolute error when both steps lie inside the image. A visually conspicuous error can therefore have little effect on the average score.

I use a U-Net~\cite{ronneberger2015unet} with a frozen DINOv2-Small transformer~\cite{oquab2023dinov2} to combine scene context with local spatial detail. Four learned projections inject transformer features into the convolutional encoder. During reconstruction, the decoder uses its coarser features to determine how much context to draw from each skip connection. I call this operation \emph{scale-space detail attention} (SSDA). Its parallel convolutions operate on the same grid but sample their surroundings at different intervals. This lets the network use context when deciding whether a visible line marks a change in depth or a change in surface appearance.

The choice of supervision also affects transfer across environments. Measured depth provides direct observations of real scenes, rendered geometry supplies dense targets, and teacher predictions extend supervision to photographs for which measured depth is unavailable. I combined these sources in stages to broaden the range of objects, layouts, and imaging conditions seen during development. The qualitative analysis examines how these cues appear in individual predictions. Establishing accuracy across lighting and weather conditions requires independent depth measurements for each condition.

My contributions are
\begin{enumerate}
\item a hybrid encoder that combines four intermediate DINOv2 representations with a full-resolution convolutional path for relative depth estimation,
\item a decoder-conditioned attention mechanism that selects spatial scales for skip features, together with an analysis of its gradients and computational cost,
\item a staged training approach combining geometric and teacher-generated supervision under an explicit relative-depth convention, and
\item a distributed implementation and a qualitative study of scene layout, object ordering, and fine detail across varied environments.
\end{enumerate}

\section{Related Work}
\subsection{Depth Discontinuities and Supervision}
Koch et al.~\cite{koch2018evaluation} introduced criteria for examining depth boundaries separately from global prediction error. SharpNet~\cite{ramamonjisoa2019sharpnet} predicts occluding contours and surface normals alongside depth and encourages consistency among these outputs. Depth Pro~\cite{bochkovskiy2024depthpro} also evaluates the sharpness of predicted boundaries. Parallax predicts one scalar field. Its boundary supervision comes from spatial derivatives of the target depth, so it requires no separate contour labels.

MiDaS~\cite{ranftl2020midas} addresses the difficulty of combining depth supervision across datasets through objectives that account for differences in scale and offset. Depth Anything V2~\cite{yang2024depthanythingv2} combines precise synthetic supervision with pseudo-labels for real photographs. In Parallax, target preparation determines the numerical scale before training. The loss then compares scores directly. This makes the direction and normalization of each source part of the learning problem.

\subsection{Feature Fusion and Skip Attention}
Dense Prediction Transformers~\cite{ranftl2021dpt} reassemble intermediate token sequences into spatial features for dense decoding. Parallax projects these features into a trainable convolutional encoder. An addition at an intermediate level affects both the corresponding skip and the deeper features produced by subsequent pooling. Zero-initialized projections, also used to connect networks in ControlNet~\cite{zhang2023controlnet}, allow a new branch to start with zero contribution.

Attention U-Net~\cite{oktay2018attention} uses coarse context to gate encoder features. Dilated convolutions~\cite{yu2016dilated} and atrous spatial pyramid pooling~\cite{chen2017rethinking} provide multiple spatial supports. Squeeze-and-excitation~\cite{hu2018squeeze} uses pooled descriptors to recalibrate channels, and selective kernels~\cite{li2019selective} introduce competition among branches. SSDA draws its selection weights from the decoder while applying the branches to the encoder. The mixed response helps construct a mask. The tensor sent to the decoder retains a direct path from the original encoder feature.

Table~\ref{tab:positioning} compares the information used to construct each attention or fusion operation. The distinction matters at a skip connection because the decoder already contains information from deeper levels, whereas the encoder retains the spatial resolution needed to locate a boundary.

\begin{table*}[t]
\centering
\caption{How Parallax uses established attention and feature fusion mechanisms.}
\label{tab:positioning}
\begin{tabular}{@{}p{0.20\textwidth}p{0.33\textwidth}p{0.39\textwidth}@{}}
\toprule
Mechanism & Operation in the cited work & Use in Parallax\\
\midrule
Attention U-Net~\cite{oktay2018attention} & A coarse gating signal modulates the encoder skip. & A second logit from the full skip grid refines the spatial gate before the sigmoid.\\
Selective kernels~\cite{li2019selective} & Aggregated branch features determine a softmax over receptive fields. & The coarser decoder state determines the scale weights applied to encoder features.\\
Atrous pooling~\cite{chen2017rethinking} & Parallel filters sample context at several dilation rates. & The branch mixture contributes to a scalar mask that controls a residual correction.\\
DPT~\cite{ranftl2021dpt} & Reassembled tokens supply spatial features for dense decoding. & Projected tokens enter the convolutional encoder before subsequent pooling and skip processing.\\
\bottomrule
\end{tabular}
\end{table*}

\section{Problem Formulation and Learning Strategy}
\label{sec:task}
For a color image $I\in[0,1]^{H\times W\times3}$, Parallax predicts a scalar field
\begin{equation}
 \widehat Q=f_{\Theta}(I;\Phi)\in[0.5,10]^{H\times W}.
 \label{eq:task}
\end{equation}
The parameters $\Phi$ belong to the frozen transformer. The trainable parameters $\Theta$ include the convolutional encoder and decoder, feature projections, attention modules, and output head. The desired ordering is $\hat q_i>\hat q_j$ when the surface at pixel $i$ is closer to the camera than the surface at pixel $j$. The output also encodes the spacing between scores within an image. Recovering this spacing is a stronger requirement than ranking pixels alone.

A training example pairs $I$ with a prepared target $Q$. For measured or rendered depth $D$, I write $Q=\mathcal N_D(D)$. For teacher $T$, the target is $Q=\mathcal N_T(T(I))$. The two transformations account for the direction and range of the source maps. In particular, a teacher that already assigns larger values to nearer surfaces needs a different transformation from a sensor that reports distance.

Let $\mathcal D_s$ denote the prepared pairs available in stage $s$. The empirical objective at that stage is
\begin{equation}
 \widehat{\mathcal R}_s(\Theta;\Phi)=
 \frac{1}{|\mathcal D_s|}
 \sum_{(I,Q)\in\mathcal D_s}
 \mathcal L\bigl(Q,f_{\Theta}(I;\Phi)\bigr).
 \label{eq:risk}
\end{equation}
Training minimizes~\eqref{eq:risk} over $\Theta$ with $\Phi$ fixed. When successive stages share parameters, the later stage can start from the preceding weights. This sequence differs from training on a fixed mixture of all sources. For instance, a late stage containing only photographic pseudo-labels supplies no direct gradient from an earlier geometric target.

The transformer and the depth teachers play different roles in this formulation. DINOv2 provides features each time the model runs. The teachers supply offline labels and are absent from the student forward pass. Consequently, changing a teacher changes the targets used for optimization, whereas changing the frozen backbone changes the representation used at inference.

\section{Data and Target Representation}
\subsection{Progressive Training Data}
Table~\ref{tab:datasets} summarizes the eight datasets used across the training stages. The reported counts total approximately 9.24 million images, excluding transformer pretraining. SceneNet RGB-D supplied just over half of this total. The four photographic datasets together contributed approximately 3.96 million images with teacher-generated depth. The counts describe the combined training collection across stages and do not account for repeated passes over the same images.

\begin{table*}[t]
\centering
\caption{Number of images used for training from each dataset, image content, and the role of each dataset in depth estimation.}
\label{tab:datasets}
\begin{tabular}{@{}p{0.195\textwidth}rp{0.30\textwidth}p{0.315\textwidth}@{}}
\toprule
Dataset & Images & Image content & Role in depth estimation\\
\midrule
\multicolumn{4}{@{}l}{\textit{Measured depth}}\\
\addlinespace[2pt]
NYU Depth V2~\cite{silberman2012indoor} & $52{,}000$ & Indoor RGB-D views of homes and offices. & Learn the relative positions of furniture, walls, and floors.\\
\addlinespace[3pt]
DIODE~\cite{vasiljevic2019diode} & $\sim25{,}000$ & Indoor and outdoor photographs with laser-scanned depth. & Extend measured supervision to outdoor structures at greater distances.\\
\addlinespace[3pt]
ScanNet~\cite{dai2017scannet} & $\sim200{,}000$ & RGB-D frames of rooms viewed from multiple camera positions. & Capture changes in perspective and occlusion across indoor views.\\
\midrule
\multicolumn{4}{@{}l}{\textit{Rendered depth}}\\
\addlinespace[2pt]
SceneNet RGB-D~\cite{mccormac2017scenenet} & $\sim5{,}000{,}000$ & Synthetic views of furnished rooms with dense depth maps. & Learn planar surfaces and depth transitions at object contours.\\
\midrule
\multicolumn{4}{@{}l}{\textit{Teacher-generated depth}}\\
\addlinespace[2pt]
COCO 2017~\cite{lin2014coco} & $\sim160{,}000$ & Everyday scenes with overlapping people, animals, and objects. & Separate foreground objects from partially occluded backgrounds.\\
\addlinespace[3pt]
\raggedright Google Landmarks Dataset v2~\cite{weyand2020google} & $1{,}500{,}000$ & Buildings, monuments, and natural landmarks seen from varied viewpoints. & Relate nearby objects to distant structures in large outdoor scenes.\\
\addlinespace[3pt]
Places365~\cite{zhou2017places} & $1{,}200{,}000$ & Photographs from 365 scene categories, including cities, forests, and deserts. & Broaden coverage of spatial layouts from enclosed interiors to open landscapes.\\
\addlinespace[3pt]
Open Images V7~\cite{kuznetsova2020openimages,openimagesv7} & $\sim1{,}100{,}000$ & Cluttered scenes containing people, vehicles, animals, and vegetation. & Vary foreground shapes, sizes, and the contexts in which they appear.\\
\midrule
\textbf{Total} & $\sim9.24\,\mathrm{M}$ & \multicolumn{2}{l}{Combined count across the eight sources, rounded.}\\
\bottomrule
\end{tabular}
\end{table*}

I used Depth Anything V2~\cite{yang2024depthanythingv2} as the principal teacher and Depth Pro~\cite{bochkovskiy2024depthpro} for a smaller auxiliary set of approximately 8,000 images. Open Images V7 and Places365 serve complementary purposes. Selecting photographs by object category changes which foreground subjects appear in the data. Selecting them by scene category changes the spatial context in which those subjects appear. For instance, the same type of vehicle can occupy much of the frame in a garage or a small part of a distant street.

Table~\ref{tab:development} summarizes the development sequence. I also experimented with MegaDepth~\cite{li2018megadepth} during early development of Model 2. The rows describe changes in both architecture and data, so comparisons between them cannot isolate a single intervention.

\begin{table*}[t]
\centering
\caption{Development sequence and the purpose of each change. The last row describes a comparison variant.}
\label{tab:development}
\begin{tabular}{@{}p{0.16\textwidth}p{0.37\textwidth}p{0.39\textwidth}@{}}
\toprule
Stage & Change & Purpose\\
\midrule
Baseline & Attention U-Net on NYU Depth V2 & Establish dense reconstruction from measured indoor depth.\\
SSDA & Wider convolutional blocks, revised skips, and additional RGB-D sources & Condition the processing of fine detail on the coarser decoder state.\\
Synthetic data & Rendered RGB and depth pairs from SceneNet RGB-D & Study depth transitions using geometry available directly from rendered scenes.\\
Photo supervision & Teacher targets for COCO and Google Landmarks Dataset v2, then Open Images V7 and Places365 & Extend coverage to new object categories, outdoor structures, and scene types.\\
DINOv2 fusion & Initial deep feature fusion followed by four encoder projections & Supply context to both deeper encoder features and intermediate skips.\\
DINOv3 comparison & Alternative frozen features with the same decoder design & Examine how the backbone choice affects average error and the appearance of contours.\\
\bottomrule
\end{tabular}
\end{table*}

\subsection{Paired Augmentation in Early Experiments}
An earlier NYU Depth V2 pipeline first cropped a $426\times560$ region at offset $(44,40)$ when the input dimensions allowed it. With probability $0.9$, it enlarged the pair by a random factor in $[1.05,1.15]$ and took a shared random crop. RGB values were interpolated bilinearly, while depth used nearest-neighbor sampling to avoid averaging across a discontinuity. A horizontal flip with probability $0.5$ acted on both arrays. Sampling these transformations jointly keeps the projected location of a boundary consistent between image and target.

Brightness, contrast, saturation, and hue perturbations acted on RGB alone. The contrast and saturation factors lay in $[0.9,1.1]$, and the maximum hue shift was $0.02$. The brightness adjustment of at most $0.1$ preceded division by 255, so its maximum change on the unit scale was $0.1/255$. These settings describe the early augmentation experiment. The later input pipeline reads prepared image--target pairs directly.

\subsection{Geometric Targets and Relative Scale}
Let $d_i$ denote a geometric depth that increases with distance, with $d_{\min}$ and $d_{\max}$ the per-image extrema on valid pixels. One way to express the convention that nearer points receive higher scores is
\begin{equation}
 q_i=0.5+9.5\,\frac{d_{\max}-d_i}{d_{\max}-d_{\min}+\epsilon}.
 \label{eq:depth}
\end{equation}
Here $\epsilon>0$ stabilizes division. A constant map receives the lower bound. This transformation reverses a linear depth scale. Taking the reciprocal $1/d_i$ would give different spacings between surfaces, even though it would induce the same ordering.

For a nonconstant map, neglecting $\epsilon$ and holding the valid set fixed, a change of units and origin $d'_i=ad_i+b$ with $a>0$ leaves the target unchanged because
\begin{equation}
 \frac{d'_{\max}-d'_i}{d'_{\max}-d'_{\min}}
 =\frac{a(d_{\max}-d_i)}{a(d_{\max}-d_{\min})}
 =\frac{d_{\max}-d_i}{d_{\max}-d_{\min}}.
 \label{eq:invariance}
\end{equation}
The normalization removes the two parameters required to recover physical distances. It also couples the target at each pixel to both extrema. For two surfaces separated by a fixed depth difference, doubling the image depth range halves their score difference. A single distant outlier can therefore weaken the gradient target at an otherwise unchanged foreground boundary.

\subsection{Offline Teacher Supervision}
Teacher outputs that already increase toward the camera require an order-preserving transformation. For example, the Landmarks pipeline uses the relative-depth mode of Depth Anything V2 Base on a $518\times518$ view. After resizing the teacher map $t$ to $256\times256$, it stores
\begin{equation}
 q_i^T=0.5+9.5\,\frac{t_i-t_{\min}}{t_{\max}-t_{\min}+10^{-7}}.
 \label{eq:teacher}
\end{equation}
In this pipeline, the teacher processes batches of photographs and writes paired arrays for later student training. The Landmarks preparation grouped up to 3,500 source paths per chunk. One Open Images selection requested 250,000 images containing selected object categories. A sampling request describes the intended selection and does not establish how many distinct images passed decoding and filtering.

Equations~\eqref{eq:depth} and~\eqref{eq:teacher} share a range but have opposite slopes with respect to their inputs. The early NYU preparation retained the direction of the source depth. Equation~\eqref{eq:depth} illustrates how to reverse that direction when a larger score should indicate a nearer point. A simple consistency check is to choose a pair of pixels with known foreground and background order and verify the sign of their score difference after conversion. Even when this check passes, a nonlinear teacher response can change the magnitude of the gradients used for supervision. The preparation of earlier sources varied, which limits direct comparisons across stages.

\subsection{Boundary Quality of the Targets}
During development, predictions from the early RGB-D stages appeared smoother at some contours than predictions from later stages using synthetic and teacher supervision. Several mechanisms could account for the difference. Missing measurements can remove supervision at an occlusion, and a small registration error can place a valid depth step on the wrong side of a color edge. Rendering avoids sensor registration errors but does not prevent interpolation during resizing. A teacher can produce a visually sharp step at an incorrect location. These mechanisms motivate examining how the loss treats both the position and amplitude of a transition.

\section{Parallax Architecture}
\label{sec:architecture}
\begin{figure*}[t]
  \centering
  \includegraphics[width=\textwidth]{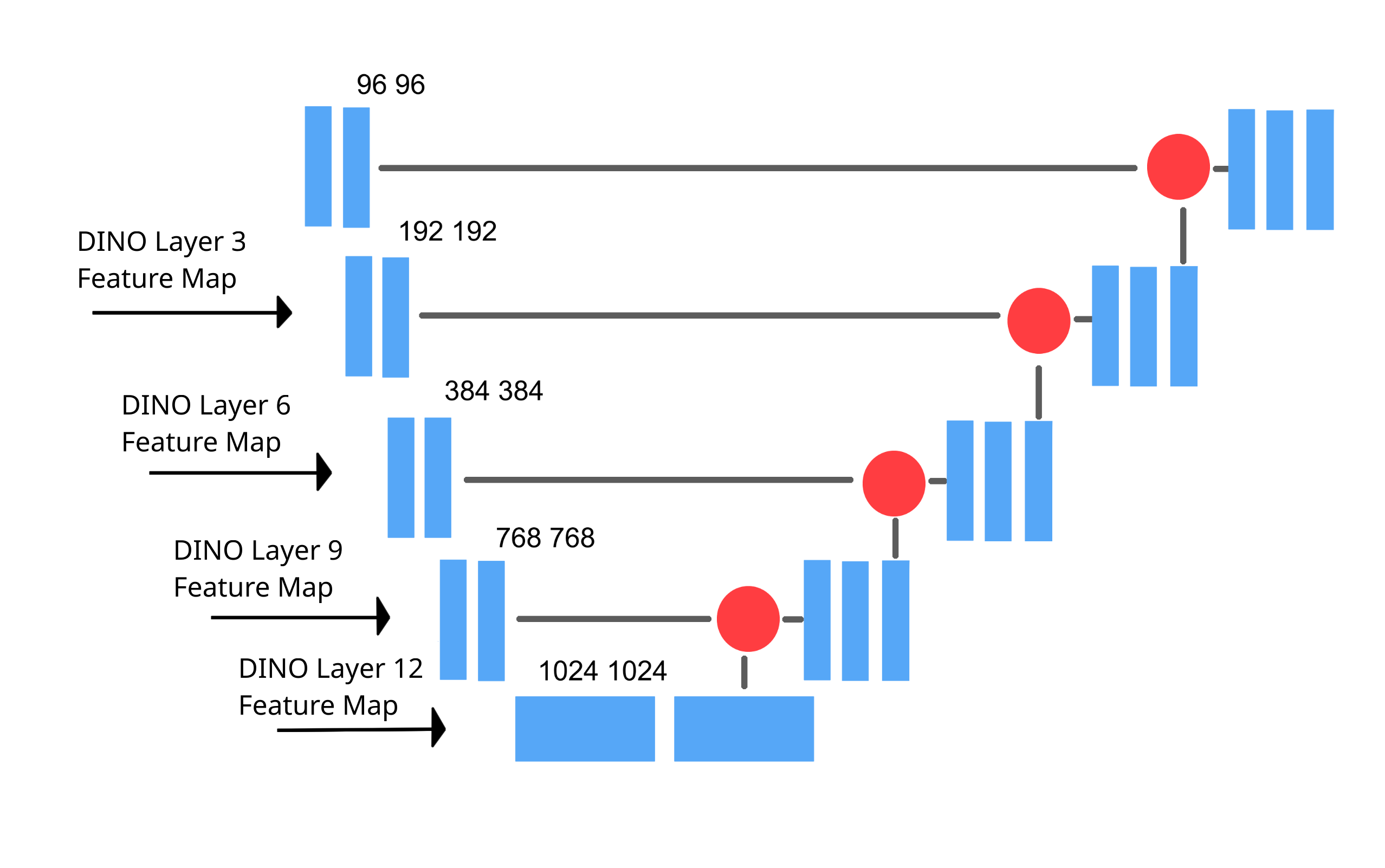}
  \caption{Parallax encoder (left), bottleneck (bottom), and decoder (right). Blue bars represent convolutional layers, and the numbers give channel counts. Black arrows mark additive fusion of projected DINOv2 features. Each red circle receives a horizontal skip and a signal from the next coarser level. The decoder concatenates the SSDA output with its upsampled features. The final single-channel prediction head is omitted.}
  \label{fig:architecture}
\end{figure*}

A single RGB photograph supplies both branches of Parallax. The convolutional path preserves the input dimensions at its output. Figure~\ref{fig:architecture} shows the connections, and Table~\ref{tab:fusion} gives the tensor sizes for the selected architecture.

\begin{table}[t]
\centering
\caption{Encoder dimensions at both spatial resolutions. The last column gives the transformer block used at each level.}
\label{tab:fusion}
\begin{tabular}{@{}lcccc@{}}
\toprule
Level & $256$ grid & $512$ grid & Channels & Block\\
\midrule
Encoder 1 & $256^2$ & $512^2$ & 96 & ---\\
Encoder 2 & $128^2$ & $256^2$ & 192 & 3\\
Encoder 3 & $64^2$ & $128^2$ & 384 & 6\\
Encoder 4 & $32^2$ & $64^2$ & 768 & 9\\
Bottleneck & $16^2$ & $32^2$ & 1024 & 12\\
\bottomrule
\end{tabular}
\end{table}

\subsection{Convolutional Encoder}
Each convolutional block applies two same-padded $3\times3$ convolutions, each followed by batch normalization (BN) and a rectified linear unit (ReLU). Between blocks, $2\times2$ max pooling halves the spatial dimensions. Spatial dropout then drops entire feature channels with probabilities $0.1$, $0.2$, $0.3$, and $0.5$ from the shallowest to the deepest encoder level. The first block preserves a full-resolution convolutional skip.

Let $\mathcal E_j$ denote the two-convolution block at level $j$, $\mathcal P$ max pooling, and $\mathcal D_j$ spatial dropout. I distinguish the convolutional output $C_j$ from the feature $X_j$ after transformer fusion. The encoder features follow the recurrence
\begin{align}
 X_1 &= C_1=\mathcal E_1(I),\\
 C_{j+1} &= \mathcal E_{j+1}
   \bigl(\mathcal D_j(\mathcal P(X_j))\bigr),\quad 1\leq j\leq4.
 \label{eq:encoder}
\end{align}
The feature $X_j$ branches before pooling. One copy supplies the skip at its native resolution, and the other advances through~\eqref{eq:encoder}. The deepest block produces $C_5$ at one sixteenth of the input height and width.

\subsection{Token Reassembly and Feature Fusion}
The frozen DINOv2-Small branch supplies the outputs of blocks $k\in\{3,6,9,12\}$. Its patch size is $14\times14$~\cite{kerasdinov2}. The feature extractor uses the last 1,296 tokens of each sequence, excluding the prefix token, and reshapes them into a $36\times36\times384$ tensor $F_k$. The embedding grid corresponds to $504\times504$ pixels of complete patches. Thus, all four features have the same native spatial resolution. Their different depths in the transformer determine how many blocks have processed each descriptor.

For transformer block $k$, let $Z_k$ contain $n_0$ prefix tokens followed by $h_pw_p$ patch tokens of width $d$. The class token and any register tokens have no individual patch location. With zero-based indexing and row-major patch order, reassembly is
\begin{equation}
 F_k[u,v,:]= Z_k[n_0+uw_p+v,:],
 \label{eq:tokens}
\end{equation}
where $0\leq u<h_p$ and $0\leq v<w_p$. For the selected DINOv2 branch, $h_p=w_p=36$ and $d=384$. The DINOv3 comparison computes the grid from the image dimensions and patch size and removes the class and register tokens before reshaping.

At levels $j=2,\ldots,5$, the encoder combines the two representations by addition,
\begin{equation}
 X_j=C_j+P_j\!\left(R_j(F_{3(j-1)})\right),
 \label{eq:fusion}
\end{equation}
where $R_j$ performs bilinear resizing to the grid of $C_j$ and $P_j$ is a learned $1\times1$ convolution. The next encoder block receives the pooled and regularized $X_j$. Resizing a coarse token grid can supply context to a fine grid, but it cannot recover within-patch detail lost during tokenization. The full-resolution skip provides a separate source of that detail.

\subsection{Zero-Initialized Adapters}
The kernel and bias of each new projection start at zero. To see why the projection can still learn, write $P_j(f)=W_j f+b_j$ and let $\delta_p$ be the loss gradient at position $p$ of $X_j$. For the resized feature vector $f_p$, the kernel gradient is
\begin{align}
 \frac{\partial\mathcal L}{\partial W_j}
 &=\sum_p\delta_p f_p^{\mathsf T},&
 \frac{\partial\mathcal L}{\partial b_j}
 &=\sum_p\delta_p .
 \label{eq:adapter}
\end{align}
Neither expression contains a factor of $W_j$. A new adapter therefore contributes zero on its first forward pass but can receive a nonzero gradient on its first backward pass. The feature extractor stays frozen. At a resolution of $h_j\times w_j$ with output width $c_j$, projecting the resized descriptors requires $h_jw_jdc_j$ multiply--accumulates. The four DINOv2 projections together contain $(384+1)(192+384+768+1024)=911{,}680$ weights and biases, independent of the destination grid sizes.

\subsection{Recursive Decoding and Prediction}
Set the initial decoder state to $Y_5=X_5$. At levels $j=4,3,2,1$, the decoder uses the recurrence
\begin{align}
 G_j &= \operatorname{ReLU}(\operatorname{BN}(V_j*Y_{j+1})),\\
 X'_j &= \operatorname{SSDA}_j(X_j,G_j),\\
 U_j &= \operatorname{ReLU}(K_j*\mathcal U_2(Y_{j+1})),\\
 Y_j &= \mathcal B_j([U_j,X'_j]).
 \label{eq:decoder}
\end{align}
Here $V_j$ is a $1\times1$ projection, $\mathcal U_2$ doubles each spatial dimension by bilinear interpolation, and $K_j$ is a $3\times3$ convolution. Brackets denote channel concatenation. The two-convolution block $\mathcal B_j$ maps the concatenated tensor back to the width of $X_j$. The gate $G_j$ comes from the state before upsampling, so its spatial dimensions are half those of the skip.

A $1\times1$ convolution maps $Y_1$ to a scalar logit $z_i$ at each pixel $i$. The output activation
\begin{equation}
 \hat q_i=5.25+4.75\tanh(z_i)
 \label{eq:head}
\end{equation}
maps the prediction to the target interval. Its derivative is
\begin{equation}
 \frac{\partial\hat q_i}{\partial z_i}
 =4.75\bigl(1-\tanh^2(z_i)\bigr).
\end{equation}
The slope is largest at the midpoint of the score range and approaches zero near either bound. For the same upstream gradient, a saturated prediction therefore sends a smaller gradient to the final convolution.

\section{Scale-Space Detail Attention}
\label{sec:ssda}
Consider a skip $X$ of size $h\times w\times C$ and its gating feature $G$ of size $(h/2)\times(w/2)\times C$. SSDA uses $G$ twice. Its spatial arrangement guides a coarse map of relevant locations, and its channel averages guide the selection of spatial scales. Both paths contribute logits to a single mask at the resolution of $X$.

\subsection{Coarse Spatial Context}
A stride-two $1\times1$ convolution $\theta$ samples $X$ on the grid of $G$. A second $1\times1$ convolution $\phi$ projects $G$ to the same width. After addition and rectification, a scalar projection $\psi$ produces a one-channel map on the coarse grid,
\begin{equation}
 S=\mathcal U_{\mathrm{nn}}\!\left(\psi\bigl(\operatorname{ReLU}
       (\theta(X)+\phi(G))\bigr)\right).
 \label{eq:spatial}
\end{equation}
Nearest-neighbor upsampling $\mathcal U_{\mathrm{nn}}$ replicates each logit over a $2\times2$ region. Consequently, this path alone assigns the same logit to all four positions. A second path can distinguish positions within that region.

\subsection{Channel-Wise Selection of Spatial Support}
Four parallel $3\times3$ convolutions operate directly on $X$. For dilation $r\in\mathcal R=\{1,2,4,8\}$, the branch output is
\begin{equation}
 H_r=\operatorname{ReLU}\!\left(\operatorname{BN}_r(K_r *_r X)\right),
\end{equation}
where $*_r$ denotes convolution with dilation $r$ and padding that preserves the grid. Each branch returns $C$ channels. The nine samples of a kernel span $2r+1$ positions along each axis, giving widths of 3, 5, 9, and 17 grid cells. These are spans of sparse kernels. Even the widest branch samples only nine locations per input channel at an interior pixel.

Global average pooling of $G$ produces a vector $g$ of length $C$. Two affine layers, with a ReLU between them, map $g$ through a hidden width of $C/4$ to $4C$ logits. Reshaping gives a matrix $\ell\in\mathbb R^{4\times C}$. For channel $c$ at position $p$,
\begin{align}
 a_{r,c} &= \frac{\exp(\ell_{r,c})}
                 {\sum_{s\in\mathcal R}\exp(\ell_{s,c})}, \label{eq:scales}\\
 D_{p,c} &= \sum_{r\in\mathcal R} a_{r,c} H_{r,p,c}.
 \label{eq:mix}
\end{align}
The softmax runs over scales separately for each channel. Because the coefficients are positive and sum to one, the mixture satisfies
\begin{equation}
 \min_{r\in\mathcal R}H_{r,p,c}\leq D_{p,c}
 \leq\max_{r\in\mathcal R}H_{r,p,c}.
 \label{eq:convex}
\end{equation}
This bound applies before projection to a scalar logit. The coefficients can vary between images and channels. Within a single channel of one image, every position uses the same four coefficients.

\subsection{Learning to Select a Scale}
Holding the branch responses fixed, the derivative of the softmax with respect to a logit for scale $s$ is
\begin{equation}
 \frac{\partial a_{r,c}}{\partial\ell_{s,c}}
 = a_{r,c}(\mathbf 1[r=s]-a_{s,c}).
\end{equation}
Substitution into~\eqref{eq:mix} gives
\begin{equation}
 \frac{\partial D_{p,c}}{\partial\ell_{s,c}}
 =a_{s,c}(H_{s,p,c}-D_{p,c}).
 \label{eq:mixturegradient}
\end{equation}
Thus a branch can change the mixture only where it differs from the weighted response. If all four branches agree at a location, adjusting the scale logits cannot change that location's response. For the loss of one image, the shared weights give
\begin{equation}
 \frac{\partial\mathcal L}{\partial\ell_{s,c}}
 =a_{s,c}\sum_p
 \frac{\partial\mathcal L}{\partial D_{p,c}}
 (H_{s,p,c}-D_{p,c}).
 \label{eq:scalegradient}
\end{equation}
Two locations can contribute gradients of opposite sign. For example, a wide support may help estimate the interior of a large surface while mixing responses from opposite sides of a thin object. The pooled selector must reconcile these contributions within a channel. The spatial path can still vary its response locally.

\subsection{Residual Modulation}
A learned $1\times1$ projection $\rho$ reduces $D$ to one logit per location. The complete transformation is
\begin{align}
 A_p &= \sigma\!\left(S_p+\rho(D_p)\right), \label{eq:mask}\\
 X'_p &= \operatorname{BN}\!\left(X_p+P_o(A_p X_p)\right),
 \label{eq:residual}
\end{align}
where $\sigma$ is the logistic sigmoid and $P_o$ is a $1\times1$ convolution with $C$ outputs. The decoder receives $X'$. While the scale weights vary by channel, $A_p$ is a single scalar shared by all channels. For neighboring pixels within one replicated cell of $S$, the difference in their pre-sigmoid logits comes entirely from $\rho(D_p)$. Thus, even a contour narrower than a coarse cell can affect the mask.

Writing $P_o(v)=W_o v+b_o$ makes the residual behavior explicit. Before normalization, the transformed feature is $(\mathbf I_C+A_p W_o)X_p+b_o$, where $\mathbf I_C$ is the identity matrix. A small gate weakens the learned channel transformation while leaving the additive path from $X_p$ intact. A large gate can amplify or attenuate individual components through $W_o$. Thus, the mask measures the strength of a learned correction. It has no direct interpretation as the probability of a depth edge.

\subsection{Gradient Flow Through the Residual Path}
Let $\bar X_p$ denote the feature immediately before the final BN in~\eqref{eq:residual}. Holding $G$ fixed, the partial Jacobian between output position $p$ and input position $q$ is
\begin{equation}
 \frac{\partial\bar X_p}{\partial X_q}
 =\mathbf 1[p=q](\mathbf I_C+A_p W_o)
  +(W_o X_p)(\nabla_{X_q} A_p)^{\mathsf T}.
 \label{eq:jacobian}
\end{equation}
The first term includes the identity contribution of the residual path. The second term describes how an input location can affect a different output location through the gate. This term can be nonzero even when $p\ne q$, since a dilated filter at $p$ may sample $X_q$. The full network also has derivatives through $G$ and the final normalization. Equation~\eqref{eq:jacobian} describes the local skip transformation and gives no guarantee about the magnitude of gradients through the entire network.

\subsection{Computational Cost}
At each level the four branches contain $36C^2$ kernel weights and require $36hwC^2$ multiply--accumulates (MACs) under dense convolution counting. Between consecutive encoder levels, the area falls by four and the channel count doubles. These effects cancel in the MAC count. Thus each level contributes the same number of MACs, although the deepest skip contains the most weights.

Across the four skips, the dilated kernels alone contain approximately 28.2 million weights and require 347.9 billion MACs for a $512\times512$ image. Halving both input dimensions reduces this count to 87.0 billion MACs without changing the kernels. These analytical counts exclude the gating projections, normalization, encoder, decoder, and transformer. All four branches run before selection, even if one weight dominates.

\section{Training Objective}
\label{sec:loss}
\subsection{Pixel, Gradient, and Structural Terms}
For a target $Q$ and prediction $\widehat Q$, let $M_i=\mathbf 1[q_i>0]$ and $N=\sum_i M_i+\epsilon$. Define the masked residual $E=M\odot(\widehat Q-Q)$, with $\odot$ denoting element-wise multiplication. The pixel and gradient terms are
\begin{align}
 \mathcal L_{\mathrm{pix}} &= \frac{\|E\|_1}{N},\\
 \mathcal L_{\mathrm{grad}} &=
 \frac{\|K_x*E\|_1+\|K_y*E\|_1}{2N},
 \label{eq:grad}
\end{align}
The norms sum absolute values over the image. $K_x$ and $K_y$ are the horizontal and vertical Sobel filters. The denominator in~\eqref{eq:grad} averages over the two directions. The structural term uses the same pair of masked maps.

For the structural term, let $s$ be the mean structural similarity (SSIM)~\cite{wang2004ssim} of $M\odot Q$ and $M\odot\widehat Q$. The per-image objective is
\begin{align}
 \mathcal L_{\mathrm{str}} &= \operatorname{clip}_{[0,1]}\bigl((1-s)/2\bigr),\\
 \mathcal L &= 0.3\mathcal L_{\mathrm{pix}}
             +1.7\mathcal L_{\mathrm{grad}}
             +24\mathcal L_{\mathrm{str}}.
 \label{eq:loss}
\end{align}
The three coefficients apply to different numerical scales. Their values alone do not specify the share of the gradient that each term contributes during training.

\subsection{Absolute Error and the Earlier Reverse Huber Loss}
The pixel term in~\eqref{eq:loss} is masked mean absolute error (MAE). Earlier experiments used the reverse Huber penalty~\cite{laina2016deeper}, which assigns a quadratic penalty to large residuals. The absolute penalty has constant slope magnitude away from zero.
For a nonzero error $e_i=\hat q_i-q_i$, the pixel term gives
\begin{equation}
 \frac{\partial\mathcal L_{\mathrm{pix}}}{\partial\hat q_i}
 =\frac{M_i}{N}\operatorname{sign}(e_i).
\end{equation}
By comparison, the reverse Huber (BerHu) penalty with threshold $c>0$ is
\begin{equation}
 \rho_c(e)=
 \begin{cases}
 |e|,& |e|\leq c,\\[2pt]
 (e^2+c^2)/(2c),& |e|>c.
 \end{cases}
 \label{eq:berhu}
\end{equation}
For $|e|>c$ its derivative is $e/c$. A badly misplaced foreground surface can therefore exert greater influence under BerHu than under MAE. This distinction matters for pseudo-labels because a large discrepancy can arise from an incorrect teacher target. BerHu remains useful as a diagnostic in development, but it contributes no separate term to~\eqref{eq:loss}.

\subsection{Signed Depth Gradients}
Up to the choice of axis orientation, the Sobel kernels are
\begin{equation}
 K_x=\begin{bmatrix}
 -1&0&1\\-2&0&2\\-1&0&1
 \end{bmatrix},
 \qquad K_y=K_x^{\mathsf T}.
 \label{eq:sobel}
\end{equation}
Linearity makes~\eqref{eq:grad} equivalent to subtracting the corresponding signed derivatives of the masked maps. A constant prediction offset on a fully valid region contributes to the pixel term but vanishes under interior differentiation. Moving a depth step creates a mismatch at both its original and its predicted location. This term therefore penalizes misplaced transitions without requiring the prediction to follow every RGB edge.
For example, if a predicted step has the correct location and magnitude but its foreground and background are reversed, its gradient has the opposite sign. Comparing only gradient magnitudes would miss this error. The component-wise difference in~\eqref{eq:grad} penalizes it.

\subsection{Structural Similarity and Masking}
For corresponding windows $x$ and $y$, let $\mu_x,\mu_y$ be the local means, $\sigma_x^2,\sigma_y^2$ the variances, and $\sigma_{xy}$ the covariance. The local score is
\begin{equation}
 \operatorname{SSIM}(x,y)=
 \frac{(2\mu_x\mu_y+C_1)(2\sigma_{xy}+C_2)}
 {(\mu_x^2+\mu_y^2+C_1)(\sigma_x^2+\sigma_y^2+C_2)}.
 \label{eq:ssim}
\end{equation}
The scalar $s$ in the structural term averages these values over windows. SSIM uses an $11\times11$ Gaussian window with standard deviation $1.5$ and stabilization constants $(0.01L)^2$ and $(0.03L)^2$~\cite{tfssim}. The specified range argument $L=100$ gives constants of 1 and 9, although the score interval spans only 9.5. These constants reduce sensitivity to small changes in local statistics, particularly in low-contrast regions. The coefficient 24 must therefore be interpreted together with $L$.

The positivity mask excludes zero targets from the pixel term. Sobel and SSIM still operate on neighborhoods that may contain masked pixels. If an invalid measurement was filled before normalization and received a positive score, the mask cannot identify it. A discontinuity introduced by filling or by a teacher can consequently influence the gradient term in exactly the same way as a true boundary. In particular, multiplying by $M$ before taking derivatives can create a step at the boundary of a missing region. Retaining the original source mask would allow a separate validity test for each neighborhood.

\subsection{Interpreting Teacher Agreement}
Let $Q_T$ be a prepared teacher map and $Q^*$ an independent reference in the same representation. On their common valid support, the triangle inequality gives
\begin{equation}
 \|\widehat Q-Q^*\|_1\leq
 \|\widehat Q-Q_T\|_1+\|Q_T-Q^*\|_1.
 \label{eq:teacherbound}
\end{equation}
Only the first term on the right is observable from the student and teacher alone. Applying the same fixed linear gradient operator to all three maps gives the corresponding statement for gradient error. A student can therefore match both the values and the sharp transitions of a teacher while inheriting its geometric mistakes. Independent depth measurements are needed to estimate that second source of error.

\section{TensorFlow and TPU Implementation}
\subsection{Distributed Execution}
Table~\ref{tab:training-config} describes the continuation configuration. Model and optimizer variables are created within a TensorFlow TPU distribution strategy. For $R$ synchronous replicas and $b$ examples per replica, the global batch contains $B=Rb$ examples. The per-image objective in~\eqref{eq:loss} gives the following batch mean for the empirical risk in~\eqref{eq:risk},
\begin{equation}
 \mathcal L_B=\frac{1}{Rb}\sum_{r=1}^R\sum_{n=1}^b
 \mathcal L(Q_{rn},\widehat Q_{rn}).
 \label{eq:batchmean}
\end{equation}
Averaging the per-image ratios gives each image the same weight, even if the number of valid pixels varies. Pooling all residuals and dividing by the total valid count would instead give greater weight to densely labeled images. The custom loss returns a vector of per-image values. Equation~\eqref{eq:batchmean} defines the intended mean, while the effective gradient scaling also depends on the distributed reduction applied by the training framework.

\begin{table}[t]
\centering
\caption{Settings for the $256\times256$ continuation stage. The $512\times512$ architecture is detailed in Table~\ref{tab:fusion}.}
\label{tab:training-config}
\begin{tabular}{@{}ll@{}}
\toprule
Component & Setting\\
\midrule
Image and target grids & $256\times256$\\
Backbone view in DINOv3 test & $518\times518$\\
Transformer blocks & 3, 6, 9, 12\\
Backbone parameters & Frozen\\
Replicas / examples per replica & 8 / 5\\
Global batch & 40\\
Precision policy & Mixed bfloat16\\
Optimizer & AdamW\\
Learning rate / weight decay & $8\times10^{-5}$ / $10^{-5}$\\
MAE / Sobel / SSIM weights & $0.3$ / $1.7$ / $24$\\
SSIM range argument & 100\\
\bottomrule
\end{tabular}
\end{table}

\subsection{Role of TPU Training}
The mixed bfloat16 policy uses reduced precision for eligible operations while typically retaining trainable variables in float32~\cite{tfmixedprecision}. Fixed-size batches allow the compiled computation to reuse the same tensor shapes across steps~\cite{tftpu}. Synchronous execution partitions the examples across replicas, with the replicas contributing gradients to a shared update. Each replica still evaluates the frozen transformer and all four dilated branches for its own images. This parallelism is intended to increase the number of examples processed per unit time. Estimating the speedup or its effect on prediction quality would require a matched hardware comparison.

\subsection{Data Preparation and Storage}
The input pipeline converts paired RGB and depth arrays into TFRecord shards. Each record keeps the photograph and its target together so that shuffling preserves their correspondence.

Each TFRecord example stores three unsigned 8-bit color channels and one 16-bit floating-point depth channel. The uncompressed payload per pair is
\begin{equation}
 B_{\mathrm{pair}}=HW(3\cdot1+1\cdot2)=5HW\ \text{bytes}.
 \label{eq:storage}
\end{equation}
At $256\times256$, the payload is 327,680 bytes, compared with 1,048,576 bytes for four float32 channels. At $512\times512$, it is 1,310,720 bytes in the packed representation. These sizes exclude record headers, shuffle buffers, and decoded tensors. The memory required for the accumulated records still grows with the number of examples even when raw archives are processed sequentially.

\subsection{Input Processing and Validation}
The input pipeline interleaves parallel record reads, shuffles the training stream, and repeats it across optimization steps. Parsing casts both arrays to float32 and divides the RGB values by 255. Prefetching overlaps input preparation with accelerator execution. Both training and validation discard an incomplete final batch. For $n$ validation examples and global batch size $B$, this evaluates $B\lfloor n/B\rfloor$ examples. If the order is shuffled before batching, the omitted examples can change between evaluations. A fixed evaluation list and an explicit sample count are therefore important for comparing checkpoints.

\subsection{Optimization and Checkpointing}
AdamW~\cite{loshchilov2019decoupled} applies weight decay separately from its adaptive gradient update. For trainable parameter vector $\Theta_t$, bias-corrected moments $\widehat m_t,\widehat v_t$, learning rate $\eta_t$, and decay $\lambda$, the update has the form
\begin{equation}
 \Theta_{t+1}=(1-\eta_t\lambda)\Theta_t
 -\eta_t\frac{\widehat m_t}{\sqrt{\widehat v_t}+\epsilon_{\mathrm{opt}}}.
 \label{eq:adamw}
\end{equation}
The continuation setting scales the learning rate as $10^{-5}R$ and uses $\lambda=10^{-5}$. This gives the values in Table~\ref{tab:training-config} for eight replicas. Frozen backbone parameters are excluded from the update. Spatial dropout separately regularizes entire feature channels during training.

Periodic model checkpoints and per-step histories support continuation across stages. When the architecture changes, the weight loader permits incompatible tensors to be skipped. A newly introduced adapter can consequently start at zero while compatible layers retain learned weights. Loading compatible parameters into a model with a new optimizer does not restore the preceding moment estimates. Reproducing a continuation requires identifying which tensors were restored, the optimizer state, and the preprocessing associated with the checkpoint.

\subsection{Resolution and Backbone Variants}
The DINOv3-Small comparison~\cite{simeoni2025dinov3} uses a $518\times518$ transformer view. One variant resizes and clips the RGB input internally. A second accepts a separate view of the same photograph for the transformer. Each variant uses fixed resizing layers at the fusion destinations in Table~\ref{tab:fusion}. Changing the spatial path from 256 to 512 pixels therefore requires changing those destinations as well. Enlarging a low-resolution photograph for the transformer cannot recreate detail lost in the initial downsampling. A backbone comparison should hold the spatial resolution and source imagery fixed.

\section{Results and Interpretation}
\subsection{Research Questions and Evidence}
I consider three questions. Does decoder-conditioned selection improve the localization of depth steps? Does injecting transformer features at several encoder levels improve reconstruction beyond bottleneck fusion? Does broader photographic supervision improve transfer to new scenes? The development measurements summarize how the system evolved. The qualitative examples show where individual structures remain visible. Neither comparison varies just one factor, so Section~\ref{sec:limits} sets out separate tests for these questions.

\subsection{Development Measurements}
Table~\ref{tab:history} reports the four development configurations in chronological order. Absolute relative error (Abs Rel) and MAE quantify different aspects of prediction error. For a batch with pixel set $\mathcal P$ and positive targets $\Omega=\{i\in\mathcal P:q_i>0\}$, the evaluation functions compute
\begin{align}
 \mathrm{Abs\ Rel}
 &=\frac{1}{|\Omega|+\epsilon}\sum_{i\in\Omega}
    \frac{|\hat q_i-q_i|}{q_i},\\
 \mathrm{MAE}
 &=\frac{1}{|\mathcal P|}\sum_{i\in\mathcal P}|\hat q_i-q_i|.
\end{align}
The evaluation MAE function averages over all pixels, whereas the training pixel term excludes nonpositive targets. They agree up to numerical stabilization for fully positive maps. With higher scores for nearer points, a fixed absolute error at $q=0.5$ contributes twenty times as much to the Abs Rel sum as the same error at $q=10$. Both the choice of origin and the direction of the score therefore affect the interpretation of Abs Rel.

\begin{table*}[t]
\centering
\caption{Model versions, training data, and reported development errors. Parameter counts are approximate. Lower MAE and Abs Rel indicate closer agreement with the corresponding targets.}
\label{tab:history}
\begin{tabular}{@{}llp{0.19\textwidth}p{0.32\textwidth}rr@{}}
\toprule
Version & Parameters & Architecture & Training data & MAE $\downarrow$ & Abs Rel $\downarrow$\\
\midrule
Model 1 & 36 M & Baseline U-Net & NYU Depth V2 & 1.480 & 0.342\\
\addlinespace[4pt]
Model 2 & 91 M & U-Net with SSDA & NYU Depth V2, DIODE, ScanNet & 1.390 & 0.322\\
\addlinespace[4pt]
Model 2 v2 & 91 M & SSDA with distillation & SceneNet RGB-D, COCO 2017, Open Images V7, Google Landmarks Dataset v2 & 0.940 & 0.281\\
\addlinespace[4pt]
Model 3 & 120 M+ & Hybrid CNN with DINOv2 and SSDA & Combined collection in Table~\ref{tab:datasets}, with further training on Open Images V7 and Places365 & 0.545 & 0.180\\
\bottomrule
\end{tabular}
\end{table*}

Both reported errors decrease across the four configurations. However, model capacity, training data, and optimization changed together. A common evaluation split, target transform, and checkpoint selection rule cannot be established for all four rows. The difference between the first two rows therefore cannot be assigned to SSDA alone. Likewise, the last row describes the DINOv2 integration stage without certifying the performance of every subsequent checkpoint.

For the pseudo-labeled COCO validation set, the reference is a teacher prediction. If the teacher places a pole at background depth, a student that repeats the error incurs no penalty there. These scores measure teacher agreement in relative units. Geometric accuracy requires independent depth measurements.

\subsection{Backbone Selection}
In a separate development comparison, the DINOv3 variant achieved lower validation Abs Rel and MAE than the DINOv2 variant. Visual inspection also revealed softer transitions at some object boundaries in the DINOv3 predictions. I favored DINOv2 because contour definition matters for compositing. Visual sharpness alone cannot establish which backbone localizes depth discontinuities more accurately.

\subsection{What the Predictions Show}
\begin{figure*}[p]
\centering
\begin{minipage}[t]{0.32\textwidth}\centering
    \footnotesize\textbf{Input}\hfill\textbf{Depth}\par\smallskip
    \includegraphics[width=0.49\linewidth,height=0.08\textheight,keepaspectratio]{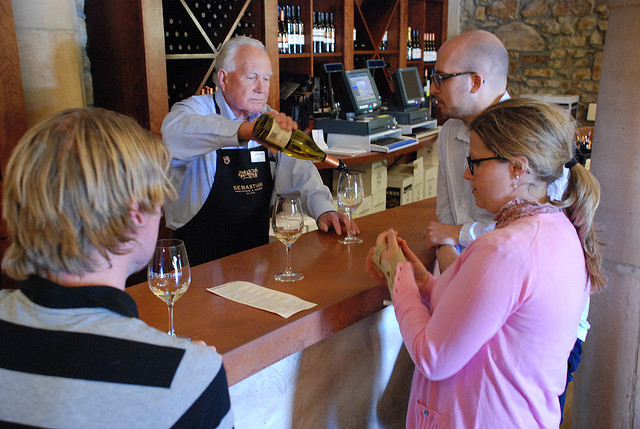}\hfill
    \includegraphics[width=0.49\linewidth,height=0.08\textheight,keepaspectratio]{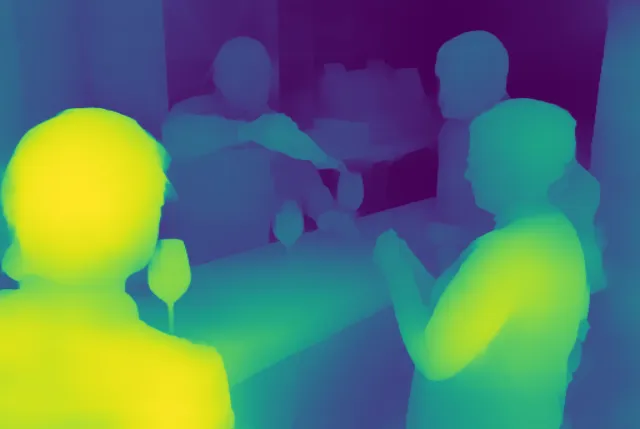}
  \end{minipage}\hfill\begin{minipage}[t]{0.32\textwidth}\centering
    \footnotesize\textbf{Input}\hfill\textbf{Depth}\par\smallskip
    \includegraphics[width=0.49\linewidth,height=0.08\textheight,keepaspectratio]{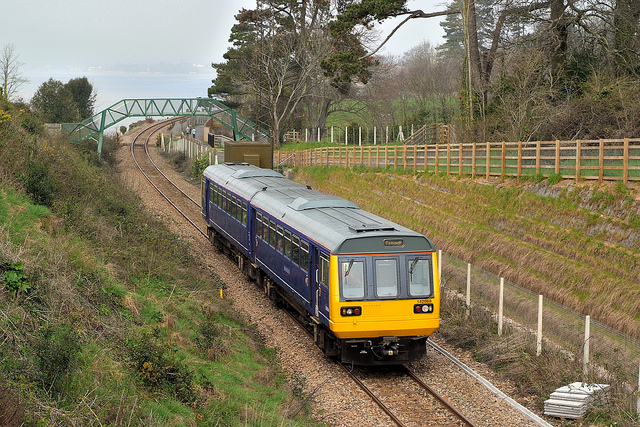}\hfill
    \includegraphics[width=0.49\linewidth,height=0.08\textheight,keepaspectratio]{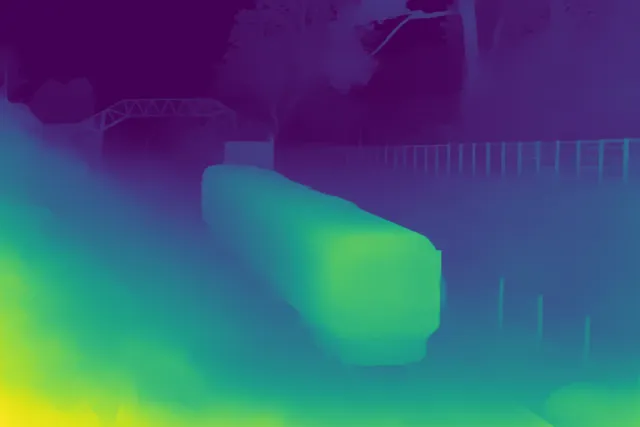}
  \end{minipage}\hfill\begin{minipage}[t]{0.32\textwidth}\centering
    \footnotesize\textbf{Input}\hfill\textbf{Depth}\par\smallskip
    \includegraphics[width=0.49\linewidth,height=0.08\textheight,keepaspectratio]{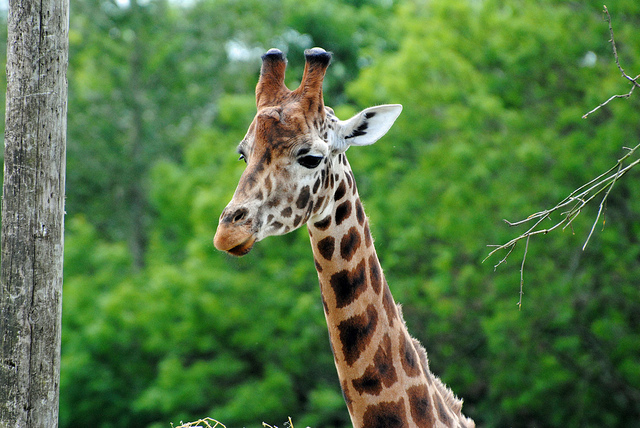}\hfill
    \includegraphics[width=0.49\linewidth,height=0.08\textheight,keepaspectratio]{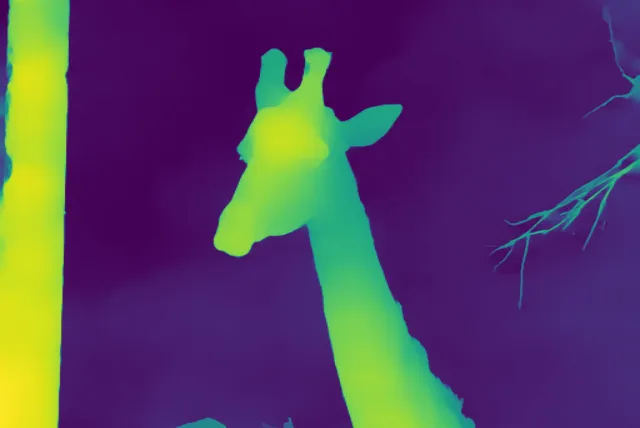}
  \end{minipage}\par\medskip
\begin{minipage}[t]{0.32\textwidth}\centering
    \footnotesize\textbf{Input}\hfill\textbf{Depth}\par\smallskip
    \includegraphics[width=0.49\linewidth,height=0.08\textheight,keepaspectratio]{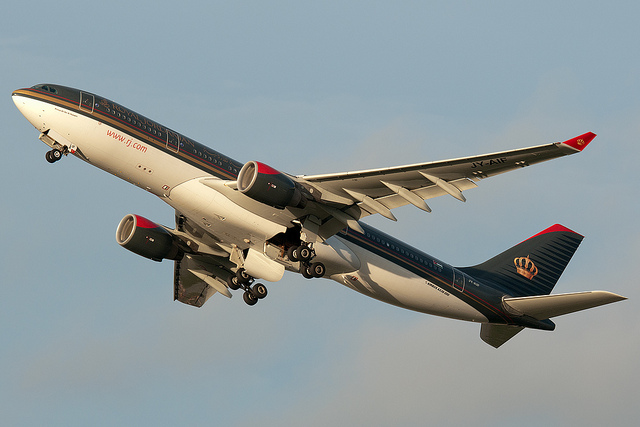}\hfill
    \includegraphics[width=0.49\linewidth,height=0.08\textheight,keepaspectratio]{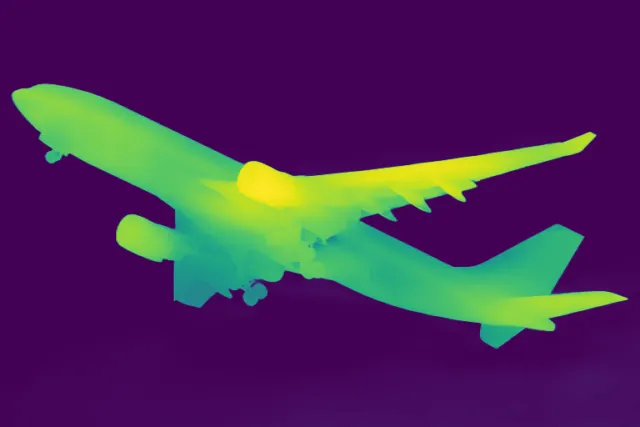}
  \end{minipage}\hfill\begin{minipage}[t]{0.32\textwidth}\centering
    \footnotesize\textbf{Input}\hfill\textbf{Depth}\par\smallskip
    \includegraphics[width=0.49\linewidth,height=0.08\textheight,keepaspectratio]{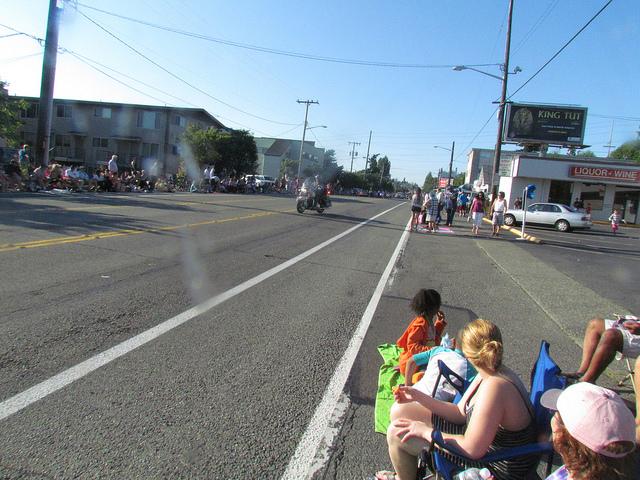}\hfill
    \includegraphics[width=0.49\linewidth,height=0.08\textheight,keepaspectratio]{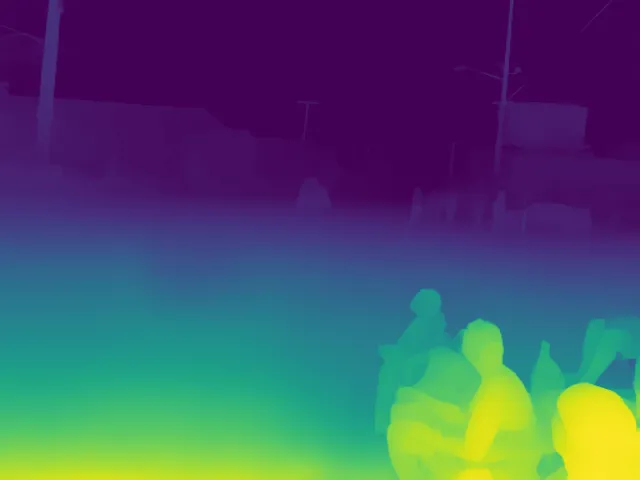}
  \end{minipage}\hfill\begin{minipage}[t]{0.32\textwidth}\centering
    \footnotesize\textbf{Input}\hfill\textbf{Depth}\par\smallskip
    \includegraphics[width=0.49\linewidth,height=0.08\textheight,keepaspectratio]{files/results/6.jpg}\hfill
    \includegraphics[width=0.49\linewidth,height=0.08\textheight,keepaspectratio]{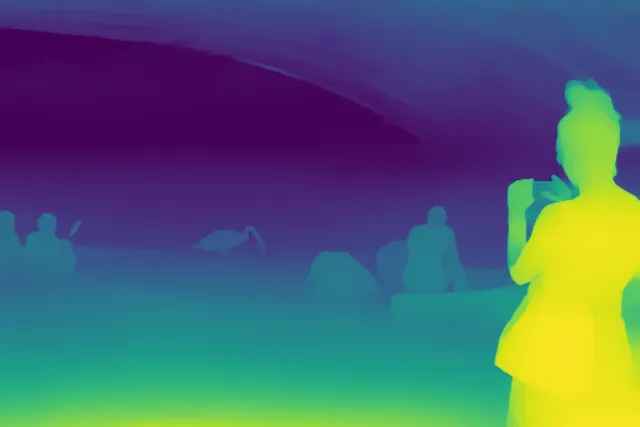}
  \end{minipage}\par\medskip
\begin{minipage}[t]{0.32\textwidth}\centering
    \footnotesize\textbf{Input}\hfill\textbf{Depth}\par\smallskip
    \includegraphics[width=0.49\linewidth,height=0.08\textheight,keepaspectratio]{files/results/7.jpg}\hfill
    \includegraphics[width=0.49\linewidth,height=0.08\textheight,keepaspectratio]{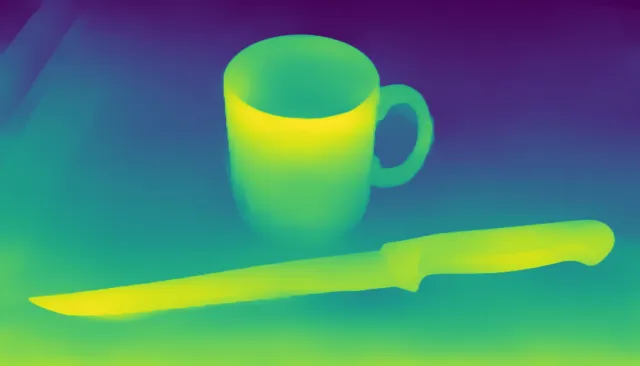}
  \end{minipage}\hfill\begin{minipage}[t]{0.32\textwidth}\centering
    \footnotesize\textbf{Input}\hfill\textbf{Depth}\par\smallskip
    \includegraphics[width=0.49\linewidth,height=0.08\textheight,keepaspectratio]{files/results/8.jpg}\hfill
    \includegraphics[width=0.49\linewidth,height=0.08\textheight,keepaspectratio]{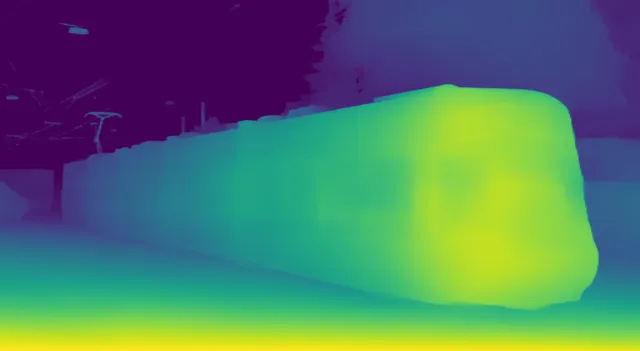}
  \end{minipage}\hfill\begin{minipage}[t]{0.32\textwidth}\centering
    \footnotesize\textbf{Input}\hfill\textbf{Depth}\par\smallskip
    \includegraphics[width=0.49\linewidth,height=0.08\textheight,keepaspectratio]{files/results/9.jpg}\hfill
    \includegraphics[width=0.49\linewidth,height=0.08\textheight,keepaspectratio]{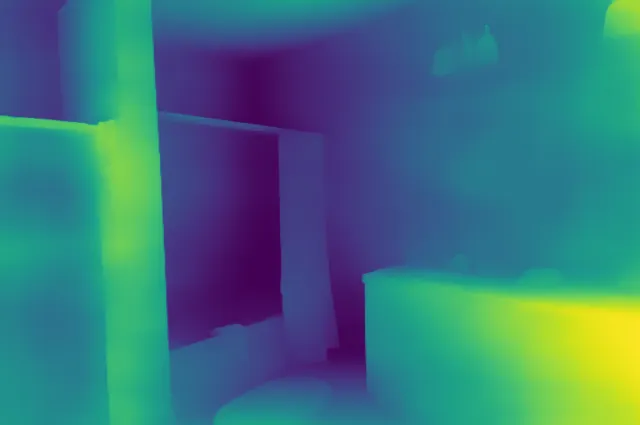}
  \end{minipage}\par\medskip
\begin{minipage}[t]{0.32\textwidth}\centering
    \footnotesize\textbf{Input}\hfill\textbf{Depth}\par\smallskip
    \includegraphics[width=0.49\linewidth,height=0.08\textheight,keepaspectratio]{files/results/10.jpg}\hfill
    \includegraphics[width=0.49\linewidth,height=0.08\textheight,keepaspectratio]{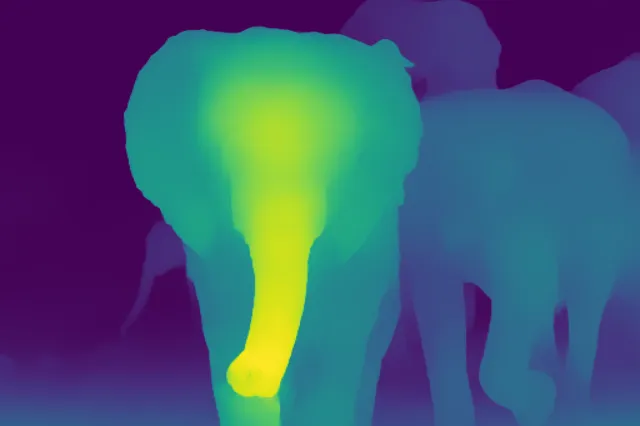}
  \end{minipage}\hfill\begin{minipage}[t]{0.32\textwidth}\centering
    \footnotesize\textbf{Input}\hfill\textbf{Depth}\par\smallskip
    \includegraphics[width=0.49\linewidth,height=0.08\textheight,keepaspectratio]{files/results/11.jpg}\hfill
    \includegraphics[width=0.49\linewidth,height=0.08\textheight,keepaspectratio]{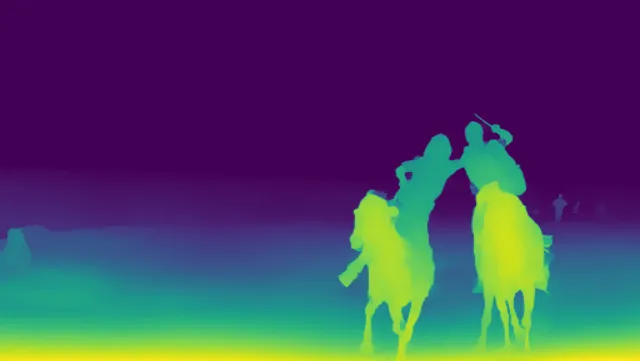}
  \end{minipage}\hfill\begin{minipage}[t]{0.32\textwidth}\centering
    \footnotesize\textbf{Input}\hfill\textbf{Depth}\par\smallskip
    \includegraphics[width=0.49\linewidth,height=0.08\textheight,keepaspectratio]{files/results/12.jpg}\hfill
    \includegraphics[width=0.49\linewidth,height=0.08\textheight,keepaspectratio]{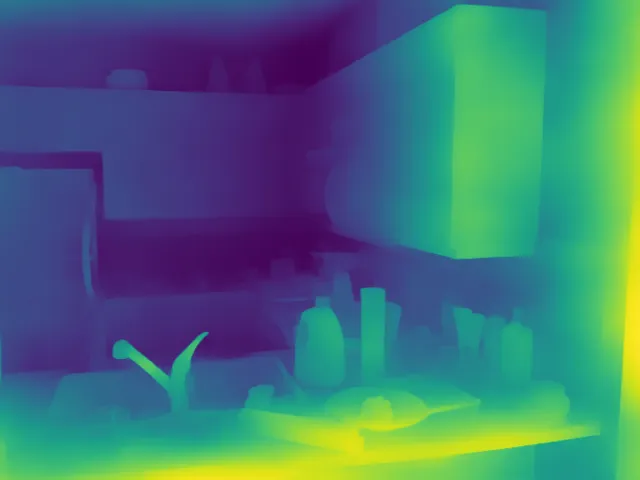}
  \end{minipage}\par\medskip
\begin{minipage}[t]{0.32\textwidth}\centering
    \footnotesize\textbf{Input}\hfill\textbf{Depth}\par\smallskip
    \includegraphics[width=0.49\linewidth,height=0.08\textheight,keepaspectratio]{files/results/13.jpg}\hfill
    \includegraphics[width=0.49\linewidth,height=0.08\textheight,keepaspectratio]{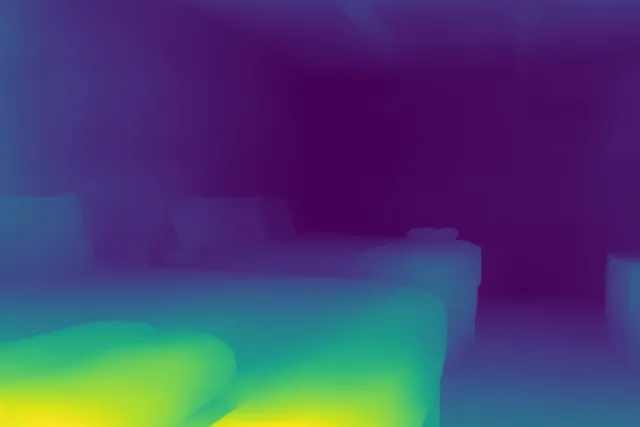}
  \end{minipage}\hfill\begin{minipage}[t]{0.32\textwidth}\centering
    \footnotesize\textbf{Input}\hfill\textbf{Depth}\par\smallskip
    \includegraphics[width=0.49\linewidth,height=0.08\textheight,keepaspectratio]{files/results/14.jpg}\hfill
    \includegraphics[width=0.49\linewidth,height=0.08\textheight,keepaspectratio]{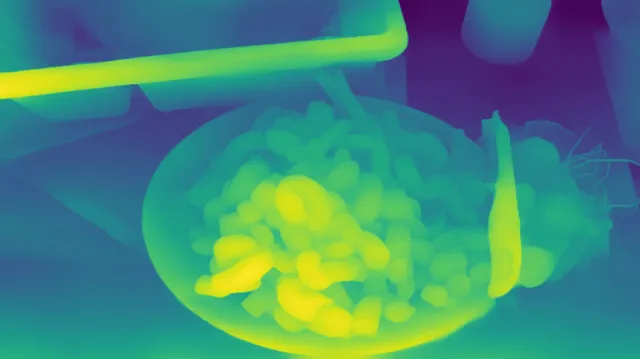}
  \end{minipage}\hfill\begin{minipage}[t]{0.32\textwidth}\centering
    \footnotesize\textbf{Input}\hfill\textbf{Depth}\par\smallskip
    \includegraphics[width=0.49\linewidth,height=0.08\textheight,keepaspectratio]{files/results/15.jpg}\hfill
    \includegraphics[width=0.49\linewidth,height=0.08\textheight,keepaspectratio]{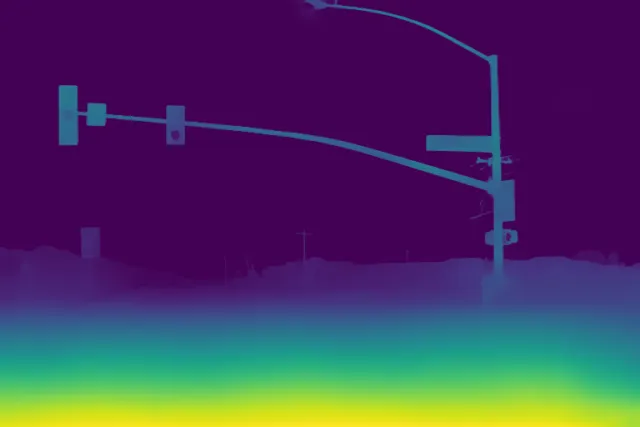}
  \end{minipage}\par\medskip
\begin{minipage}[t]{0.32\textwidth}\centering
    \footnotesize\textbf{Input}\hfill\textbf{Depth}\par\smallskip
    \includegraphics[width=0.49\linewidth,height=0.08\textheight,keepaspectratio]{files/results/16.jpg}\hfill
    \includegraphics[width=0.49\linewidth,height=0.08\textheight,keepaspectratio]{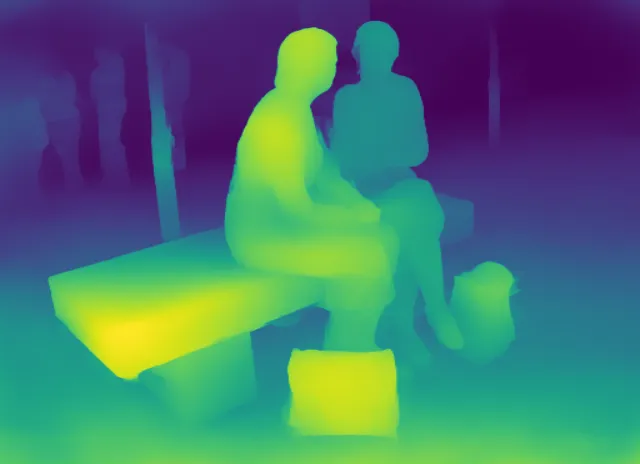}
  \end{minipage}\hfill\begin{minipage}[t]{0.32\textwidth}\centering
    \footnotesize\textbf{Input}\hfill\textbf{Depth}\par\smallskip
    \includegraphics[width=0.49\linewidth,height=0.08\textheight,keepaspectratio]{files/results/17.jpg}\hfill
    \includegraphics[width=0.49\linewidth,height=0.08\textheight,keepaspectratio]{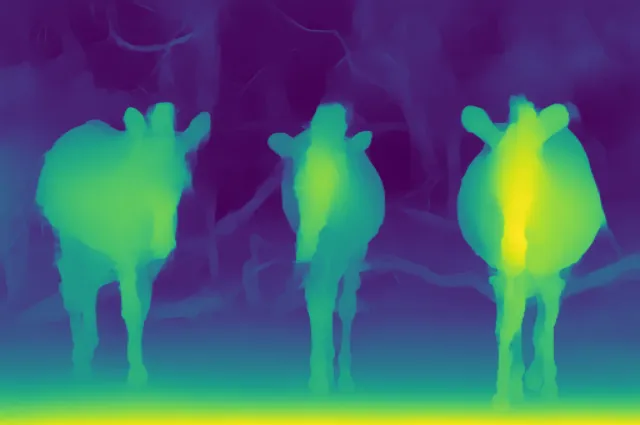}
  \end{minipage}\hfill\begin{minipage}[t]{0.32\textwidth}\centering
    \footnotesize\textbf{Input}\hfill\textbf{Depth}\par\smallskip
    \includegraphics[width=0.49\linewidth,height=0.08\textheight,keepaspectratio]{files/results/18.jpg}\hfill
    \includegraphics[width=0.49\linewidth,height=0.08\textheight,keepaspectratio]{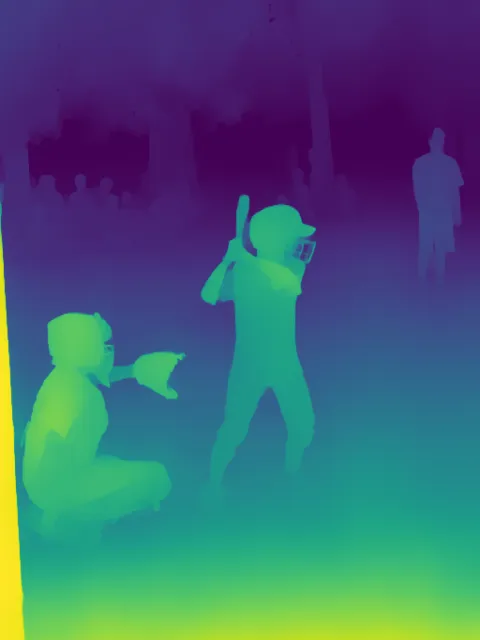}
  \end{minipage}
\caption{Qualitative depth predictions, examples 1--18. Each pair shows the input (left) and its predicted depth map (right).}
\label{fig:examples1}
\end{figure*}

\begin{figure*}[p]
\centering
\begin{minipage}[t]{0.32\textwidth}\centering
    \footnotesize\textbf{Input}\hfill\textbf{Depth}\par\smallskip
    \includegraphics[width=0.49\linewidth,height=0.08\textheight,keepaspectratio]{files/results/19.jpg}\hfill
    \includegraphics[width=0.49\linewidth,height=0.08\textheight,keepaspectratio]{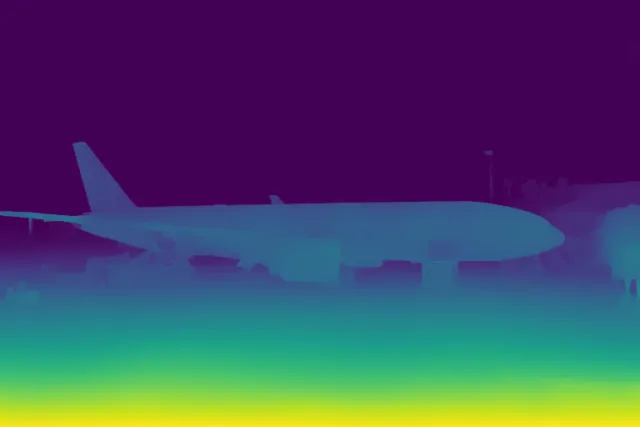}
  \end{minipage}\hfill\begin{minipage}[t]{0.32\textwidth}\centering
    \footnotesize\textbf{Input}\hfill\textbf{Depth}\par\smallskip
    \includegraphics[width=0.49\linewidth,height=0.08\textheight,keepaspectratio]{files/results/20.jpg}\hfill
    \includegraphics[width=0.49\linewidth,height=0.08\textheight,keepaspectratio]{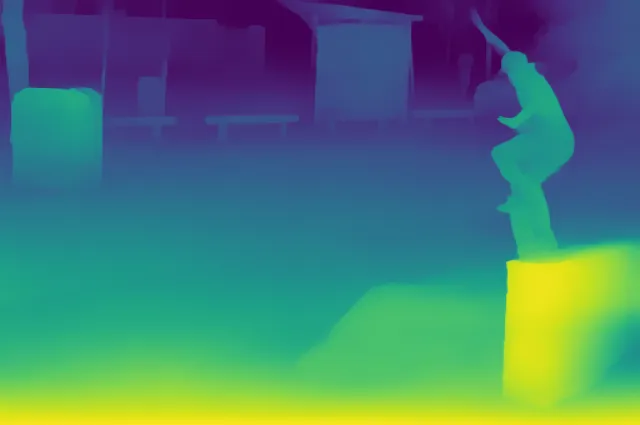}
  \end{minipage}\hfill\begin{minipage}[t]{0.32\textwidth}\centering
    \footnotesize\textbf{Input}\hfill\textbf{Depth}\par\smallskip
    \includegraphics[width=0.49\linewidth,height=0.08\textheight,keepaspectratio]{files/results/21.jpg}\hfill
    \includegraphics[width=0.49\linewidth,height=0.08\textheight,keepaspectratio]{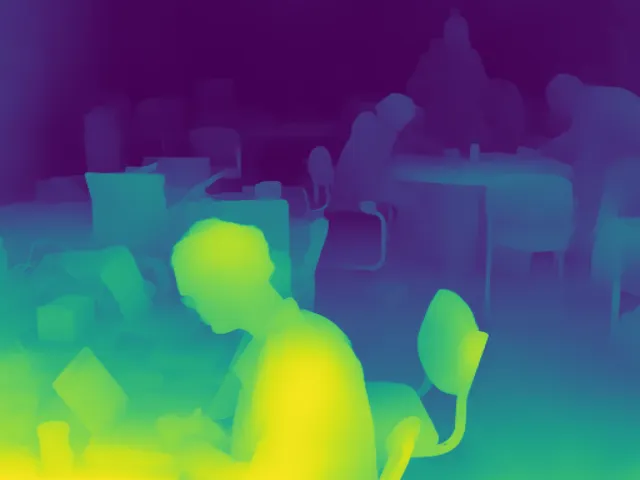}
  \end{minipage}\par\medskip
\begin{minipage}[t]{0.32\textwidth}\centering
    \footnotesize\textbf{Input}\hfill\textbf{Depth}\par\smallskip
    \includegraphics[width=0.49\linewidth,height=0.08\textheight,keepaspectratio]{files/results/22.jpg}\hfill
    \includegraphics[width=0.49\linewidth,height=0.08\textheight,keepaspectratio]{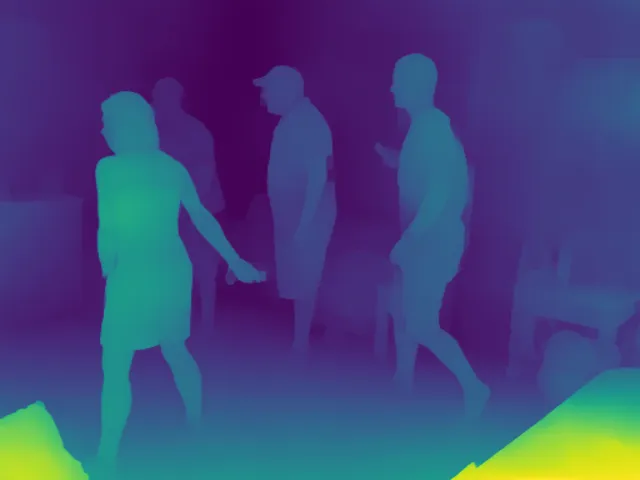}
  \end{minipage}\hfill\begin{minipage}[t]{0.32\textwidth}\centering
    \footnotesize\textbf{Input}\hfill\textbf{Depth}\par\smallskip
    \includegraphics[width=0.49\linewidth,height=0.08\textheight,keepaspectratio]{files/results/23.jpg}\hfill
    \includegraphics[width=0.49\linewidth,height=0.08\textheight,keepaspectratio]{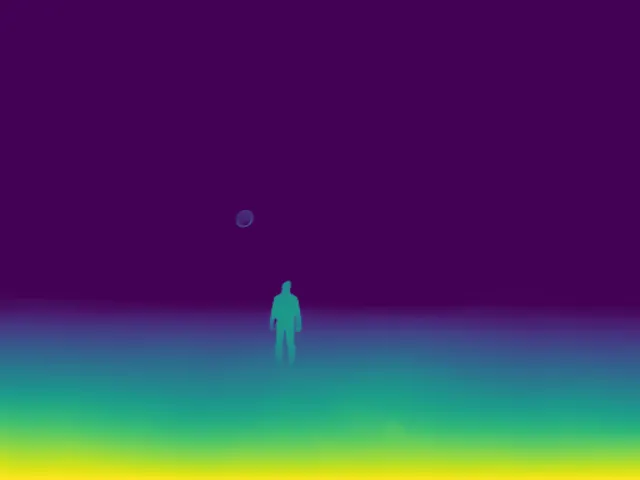}
  \end{minipage}\hfill\begin{minipage}[t]{0.32\textwidth}\centering
    \footnotesize\textbf{Input}\hfill\textbf{Depth}\par\smallskip
    \includegraphics[width=0.49\linewidth,height=0.08\textheight,keepaspectratio]{files/results/24.jpg}\hfill
    \includegraphics[width=0.49\linewidth,height=0.08\textheight,keepaspectratio]{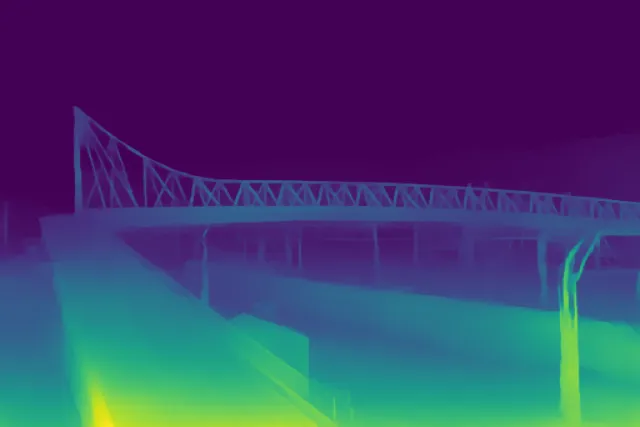}
  \end{minipage}\par\medskip
\begin{minipage}[t]{0.32\textwidth}\centering
    \footnotesize\textbf{Input}\hfill\textbf{Depth}\par\smallskip
    \includegraphics[width=0.49\linewidth,height=0.08\textheight,keepaspectratio]{files/results/25.jpg}\hfill
    \includegraphics[width=0.49\linewidth,height=0.08\textheight,keepaspectratio]{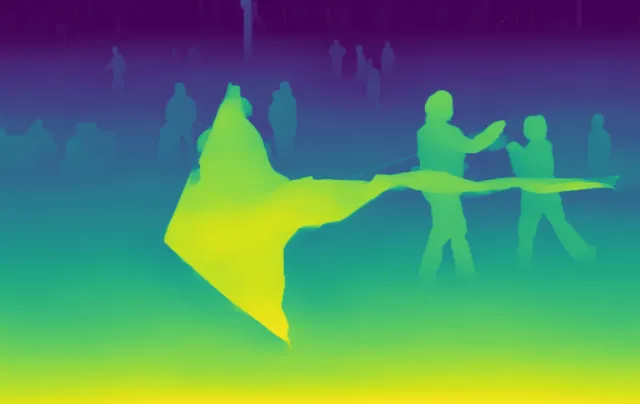}
  \end{minipage}\hfill\begin{minipage}[t]{0.32\textwidth}\centering
    \footnotesize\textbf{Input}\hfill\textbf{Depth}\par\smallskip
    \includegraphics[width=0.49\linewidth,height=0.08\textheight,keepaspectratio]{files/results/26.jpg}\hfill
    \includegraphics[width=0.49\linewidth,height=0.08\textheight,keepaspectratio]{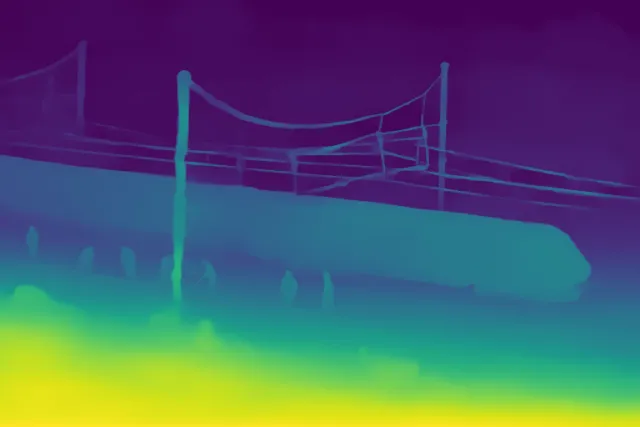}
  \end{minipage}\hfill\begin{minipage}[t]{0.32\textwidth}\centering
    \footnotesize\textbf{Input}\hfill\textbf{Depth}\par\smallskip
    \includegraphics[width=0.49\linewidth,height=0.08\textheight,keepaspectratio]{files/results/27.jpg}\hfill
    \includegraphics[width=0.49\linewidth,height=0.08\textheight,keepaspectratio]{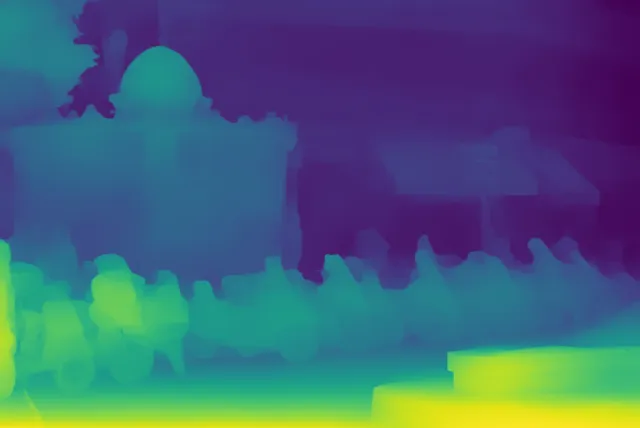}
  \end{minipage}\par\medskip
\begin{minipage}[t]{0.32\textwidth}\centering
    \footnotesize\textbf{Input}\hfill\textbf{Depth}\par\smallskip
    \includegraphics[width=0.49\linewidth,height=0.08\textheight,keepaspectratio]{files/results/28.jpg}\hfill
    \includegraphics[width=0.49\linewidth,height=0.08\textheight,keepaspectratio]{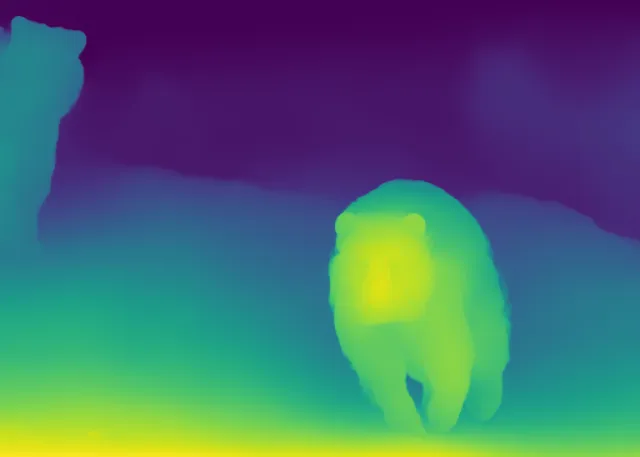}
  \end{minipage}\hfill\begin{minipage}[t]{0.32\textwidth}\centering
    \footnotesize\textbf{Input}\hfill\textbf{Depth}\par\smallskip
    \includegraphics[width=0.49\linewidth,height=0.08\textheight,keepaspectratio]{files/results/29.jpg}\hfill
    \includegraphics[width=0.49\linewidth,height=0.08\textheight,keepaspectratio]{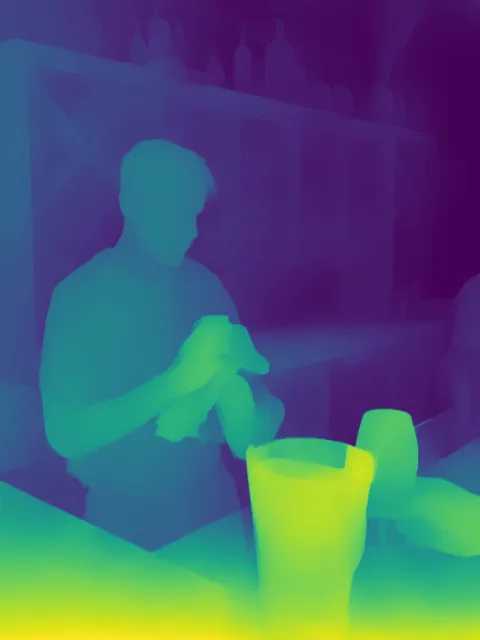}
  \end{minipage}\hfill\begin{minipage}[t]{0.32\textwidth}\centering
    \footnotesize\textbf{Input}\hfill\textbf{Depth}\par\smallskip
    \includegraphics[width=0.49\linewidth,height=0.08\textheight,keepaspectratio]{files/results/30.jpg}\hfill
    \includegraphics[width=0.49\linewidth,height=0.08\textheight,keepaspectratio]{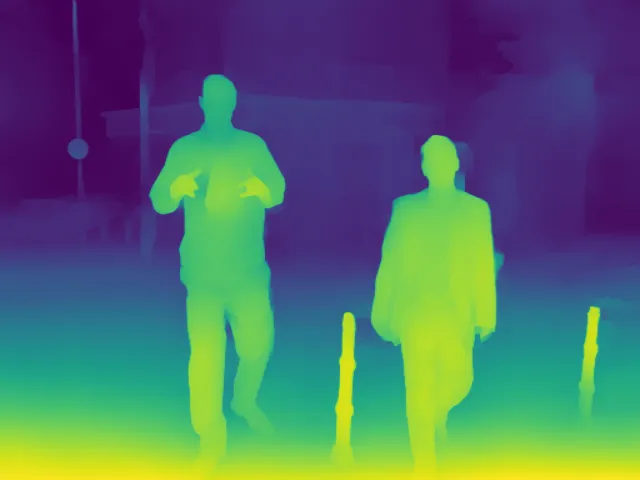}
  \end{minipage}\par\medskip
\begin{minipage}[t]{0.32\textwidth}\centering
    \footnotesize\textbf{Input}\hfill\textbf{Depth}\par\smallskip
    \includegraphics[width=0.49\linewidth,height=0.08\textheight,keepaspectratio]{files/results/31.jpg}\hfill
    \includegraphics[width=0.49\linewidth,height=0.08\textheight,keepaspectratio]{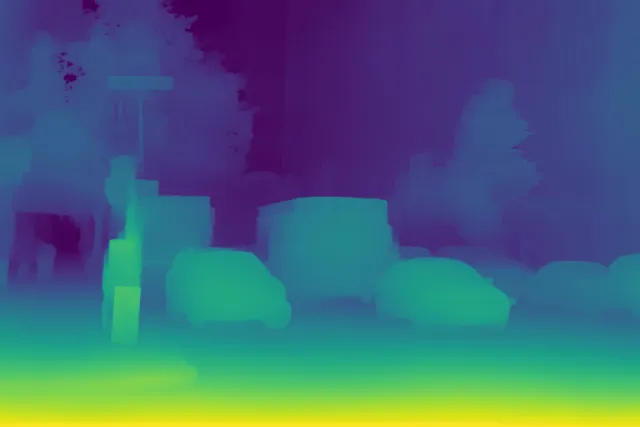}
  \end{minipage}\hfill\begin{minipage}[t]{0.32\textwidth}\centering
    \footnotesize\textbf{Input}\hfill\textbf{Depth}\par\smallskip
    \includegraphics[width=0.49\linewidth,height=0.08\textheight,keepaspectratio]{files/results/32.jpg}\hfill
    \includegraphics[width=0.49\linewidth,height=0.08\textheight,keepaspectratio]{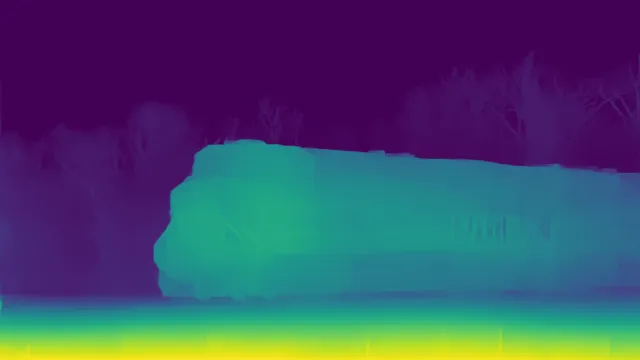}
  \end{minipage}\hfill\begin{minipage}[t]{0.32\textwidth}\centering
    \footnotesize\textbf{Input}\hfill\textbf{Depth}\par\smallskip
    \includegraphics[width=0.49\linewidth,height=0.08\textheight,keepaspectratio]{files/results/33.jpg}\hfill
    \includegraphics[width=0.49\linewidth,height=0.08\textheight,keepaspectratio]{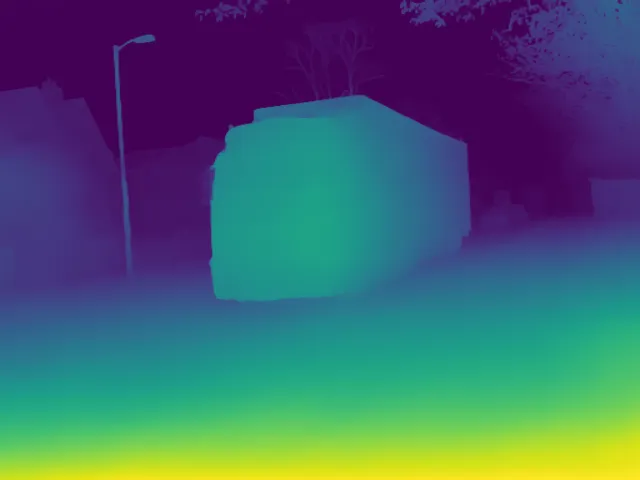}
  \end{minipage}\par\medskip
\begin{minipage}[t]{0.32\textwidth}\centering
    \footnotesize\textbf{Input}\hfill\textbf{Depth}\par\smallskip
    \includegraphics[width=0.49\linewidth,height=0.08\textheight,keepaspectratio]{files/results/34.jpg}\hfill
    \includegraphics[width=0.49\linewidth,height=0.08\textheight,keepaspectratio]{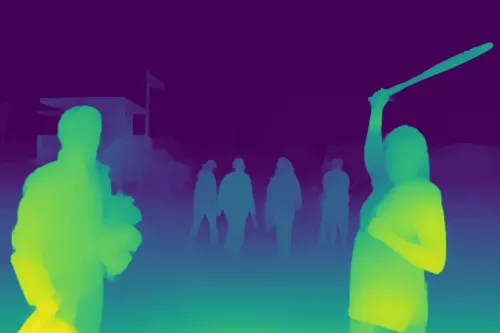}
  \end{minipage}\hfill\begin{minipage}[t]{0.32\textwidth}\centering
    \footnotesize\textbf{Input}\hfill\textbf{Depth}\par\smallskip
    \includegraphics[width=0.49\linewidth,height=0.08\textheight,keepaspectratio]{files/results/35.jpg}\hfill
    \includegraphics[width=0.49\linewidth,height=0.08\textheight,keepaspectratio]{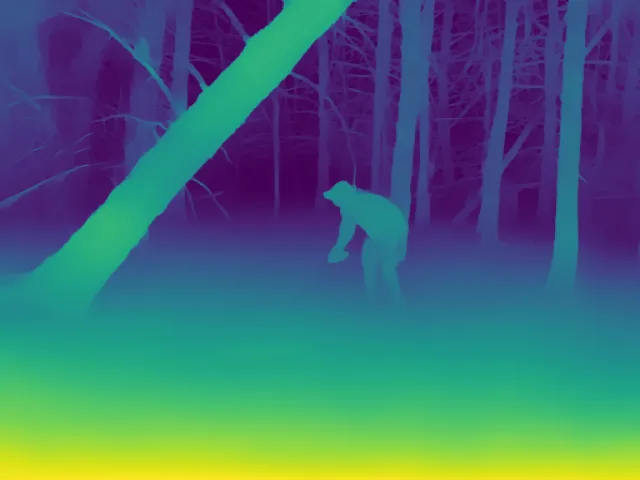}
  \end{minipage}\hfill\begin{minipage}[t]{0.32\textwidth}\centering
    \footnotesize\textbf{Input}\hfill\textbf{Depth}\par\smallskip
    \includegraphics[width=0.49\linewidth,height=0.08\textheight,keepaspectratio]{files/results/36.jpg}\hfill
    \includegraphics[width=0.49\linewidth,height=0.08\textheight,keepaspectratio]{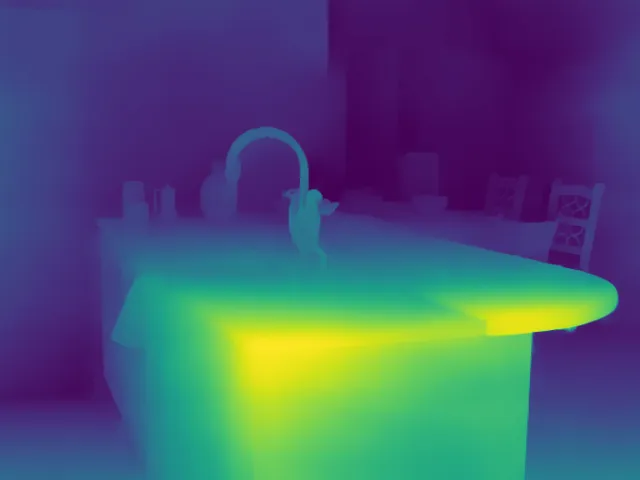}
  \end{minipage}
\caption{Qualitative depth predictions, examples 19--36. Each pair shows the input (left) and its predicted depth map (right).}
\label{fig:examples2}
\end{figure*}

\begin{figure*}[p]
\centering
\begin{minipage}[t]{0.32\textwidth}\centering
    \footnotesize\textbf{Input}\hfill\textbf{Depth}\par\smallskip
    \includegraphics[width=0.49\linewidth,height=0.08\textheight,keepaspectratio]{files/results/37.jpg}\hfill
    \includegraphics[width=0.49\linewidth,height=0.08\textheight,keepaspectratio]{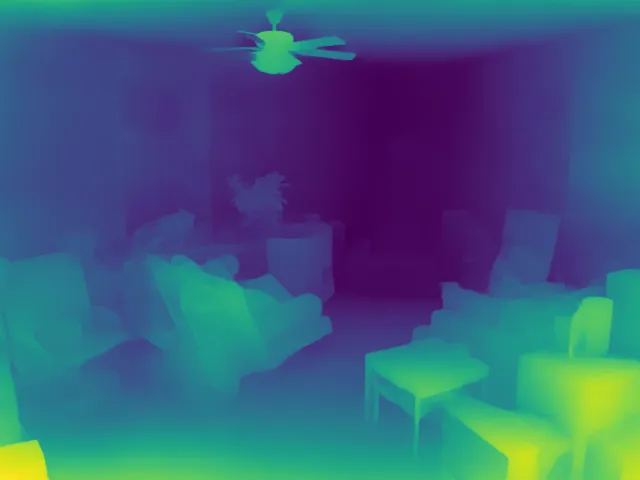}
  \end{minipage}\hfill\begin{minipage}[t]{0.32\textwidth}\centering
    \footnotesize\textbf{Input}\hfill\textbf{Depth}\par\smallskip
    \includegraphics[width=0.49\linewidth,height=0.08\textheight,keepaspectratio]{files/results/38.jpg}\hfill
    \includegraphics[width=0.49\linewidth,height=0.08\textheight,keepaspectratio]{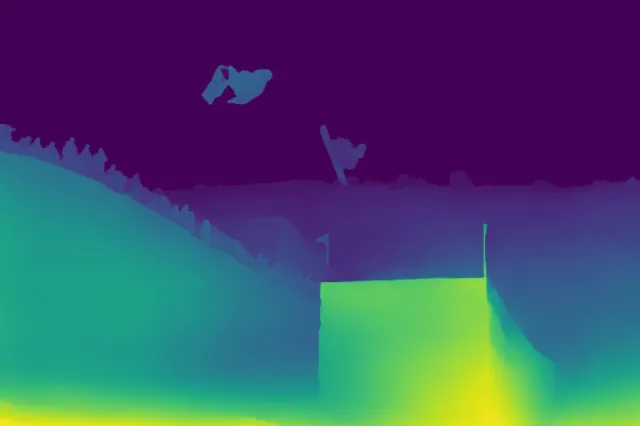}
  \end{minipage}\hfill\begin{minipage}[t]{0.32\textwidth}\centering
    \footnotesize\textbf{Input}\hfill\textbf{Depth}\par\smallskip
    \includegraphics[width=0.49\linewidth,height=0.08\textheight,keepaspectratio]{files/results/39.jpg}\hfill
    \includegraphics[width=0.49\linewidth,height=0.08\textheight,keepaspectratio]{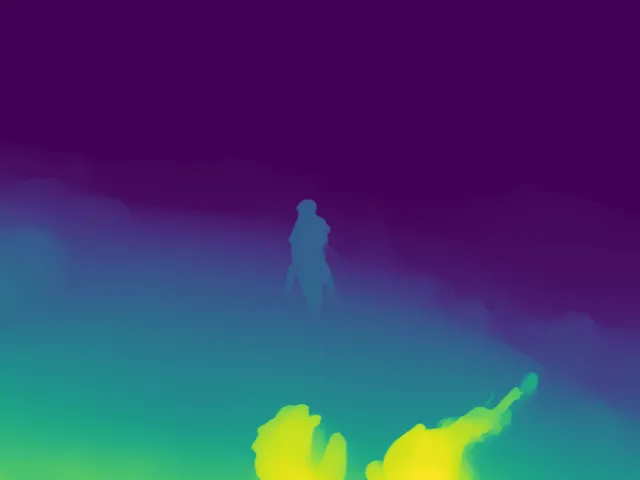}
  \end{minipage}\par\medskip
\begin{minipage}[t]{0.32\textwidth}\centering
    \footnotesize\textbf{Input}\hfill\textbf{Depth}\par\smallskip
    \includegraphics[width=0.49\linewidth,height=0.08\textheight,keepaspectratio]{files/results/40.jpg}\hfill
    \includegraphics[width=0.49\linewidth,height=0.08\textheight,keepaspectratio]{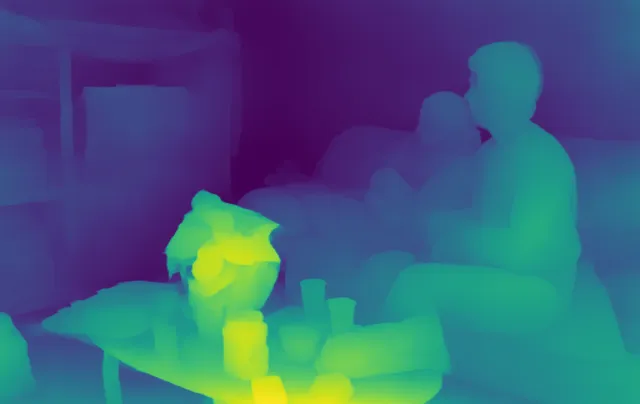}
  \end{minipage}\hfill\begin{minipage}[t]{0.32\textwidth}\centering
    \footnotesize\textbf{Input}\hfill\textbf{Depth}\par\smallskip
    \includegraphics[width=0.49\linewidth,height=0.08\textheight,keepaspectratio]{files/results/41.jpg}\hfill
    \includegraphics[width=0.49\linewidth,height=0.08\textheight,keepaspectratio]{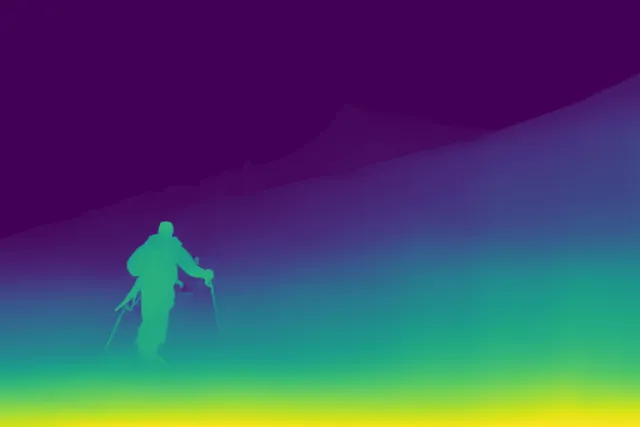}
  \end{minipage}\hfill\begin{minipage}[t]{0.32\textwidth}\centering
    \footnotesize\textbf{Input}\hfill\textbf{Depth}\par\smallskip
    \includegraphics[width=0.49\linewidth,height=0.08\textheight,keepaspectratio]{files/results/42.jpg}\hfill
    \includegraphics[width=0.49\linewidth,height=0.08\textheight,keepaspectratio]{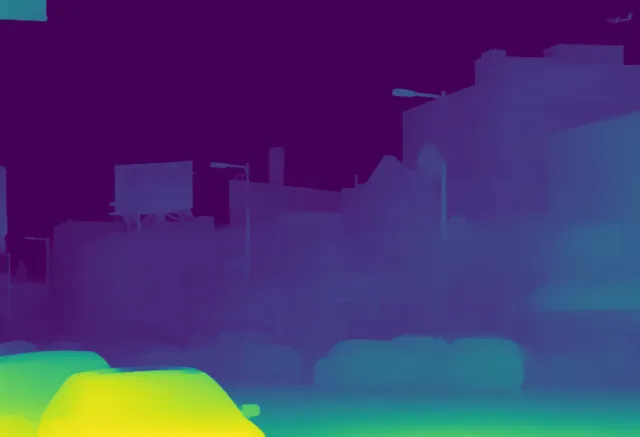}
  \end{minipage}\par\medskip
\begin{minipage}[t]{0.32\textwidth}\centering
    \footnotesize\textbf{Input}\hfill\textbf{Depth}\par\smallskip
    \includegraphics[width=0.49\linewidth,height=0.08\textheight,keepaspectratio]{files/results/43.jpg}\hfill
    \includegraphics[width=0.49\linewidth,height=0.08\textheight,keepaspectratio]{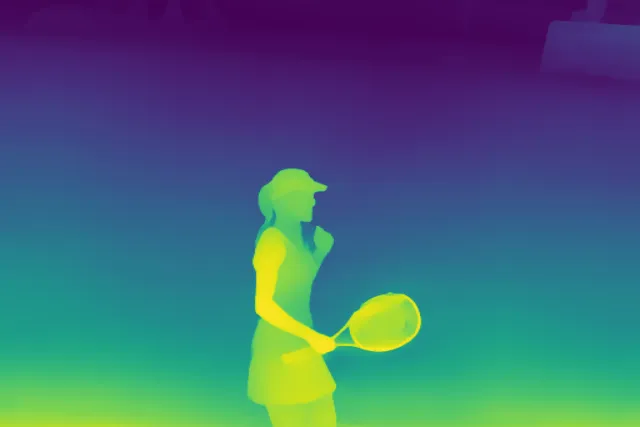}
  \end{minipage}\hfill\begin{minipage}[t]{0.32\textwidth}\centering
    \footnotesize\textbf{Input}\hfill\textbf{Depth}\par\smallskip
    \includegraphics[width=0.49\linewidth,height=0.08\textheight,keepaspectratio]{files/results/44.jpg}\hfill
    \includegraphics[width=0.49\linewidth,height=0.08\textheight,keepaspectratio]{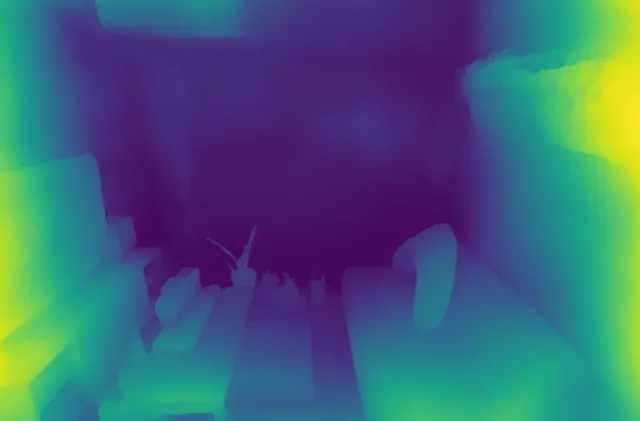}
  \end{minipage}\hfill\begin{minipage}[t]{0.32\textwidth}\centering
    \footnotesize\textbf{Input}\hfill\textbf{Depth}\par\smallskip
    \includegraphics[width=0.49\linewidth,height=0.08\textheight,keepaspectratio]{files/results/45.jpg}\hfill
    \includegraphics[width=0.49\linewidth,height=0.08\textheight,keepaspectratio]{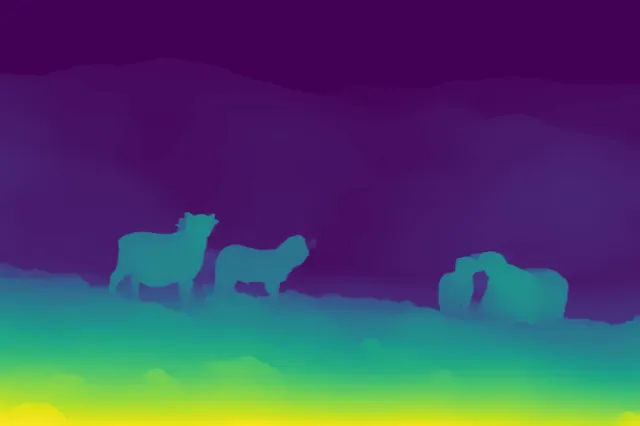}
  \end{minipage}\par\medskip
\begin{minipage}[t]{0.32\textwidth}\centering
    \footnotesize\textbf{Input}\hfill\textbf{Depth}\par\smallskip
    \includegraphics[width=0.49\linewidth,height=0.08\textheight,keepaspectratio]{files/results/46.jpg}\hfill
    \includegraphics[width=0.49\linewidth,height=0.08\textheight,keepaspectratio]{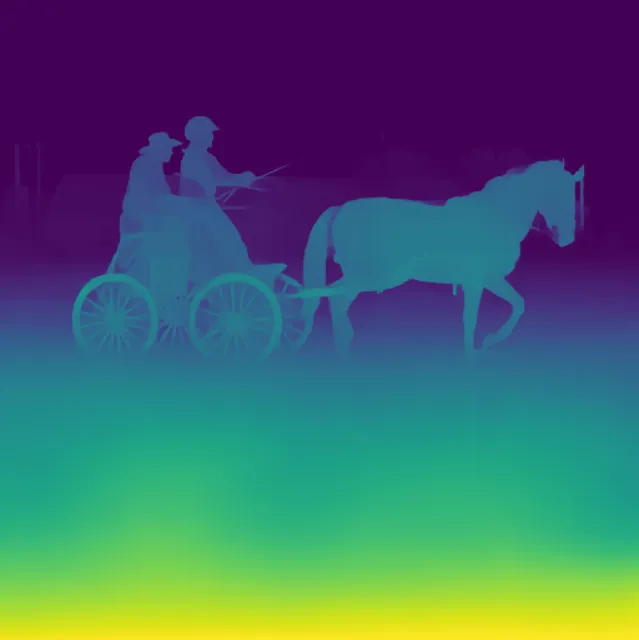}
  \end{minipage}\hfill\begin{minipage}[t]{0.32\textwidth}\centering
    \footnotesize\textbf{Input}\hfill\textbf{Depth}\par\smallskip
    \includegraphics[width=0.49\linewidth,height=0.08\textheight,keepaspectratio]{files/results/47.jpg}\hfill
    \includegraphics[width=0.49\linewidth,height=0.08\textheight,keepaspectratio]{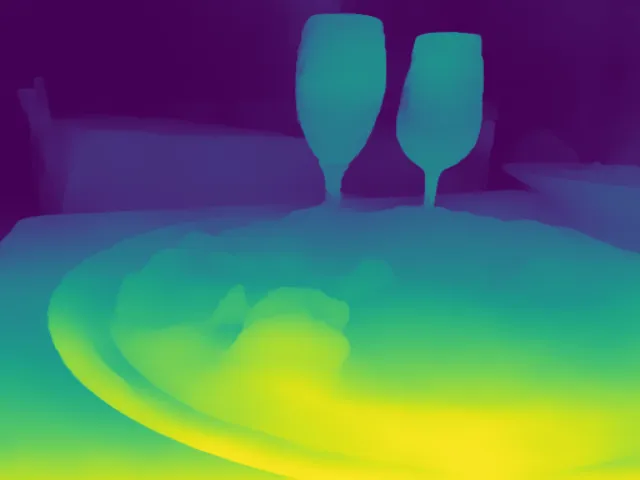}
  \end{minipage}\hfill\begin{minipage}[t]{0.32\textwidth}\centering
    \footnotesize\textbf{Input}\hfill\textbf{Depth}\par\smallskip
    \includegraphics[width=0.49\linewidth,height=0.08\textheight,keepaspectratio]{files/results/48.jpg}\hfill
    \includegraphics[width=0.49\linewidth,height=0.08\textheight,keepaspectratio]{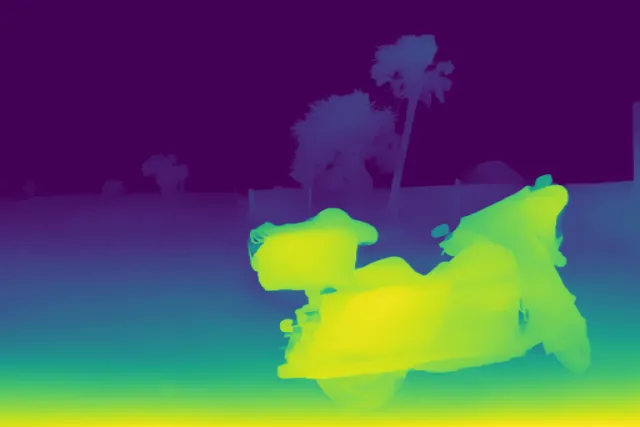}
  \end{minipage}
\caption{Qualitative depth predictions, examples 37--48. Each pair shows the input (left) and its predicted depth map (right).}
\label{fig:examples3}
\end{figure*}

Figures~\ref{fig:examples1}--\ref{fig:examples3} show all 48 input--prediction pairs for the selected DINOv2 model. Yellow indicates nearer regions and purple indicates farther regions within each image. Examples run from left to right and top to bottom within each figure.

\emph{Scene layout and illumination.}
In the hotel room (example~13), the depth map separates the two beds and follows their surfaces toward the back wall. In the nighttime street scene (example~30), the two pedestrians stand out against the more distant buildings. On the wet road in example~33, the predicted depth increases from the front of the truck along its side, and the streetlight remains distinct against the sky.

\emph{Contours and surface texture.}
The map traces the aircraft's wings, tail, and landing gear against the sky in example~4. At dusk (example~15), it follows the curved support between the traffic lights and the pole. In example~26, the overhead lines and their supports are visible above the train, while the painted stripe produces little variation in depth along the carriage. This distinction matters because both the wires and the stripe form strong edges in the photograph.

\emph{Backlighting and terrain.}
In example~23, the backlit figure stands out against the horizon. The depth map varies smoothly across the beach despite the alternating bright and dark patches on the wet sand. In example~41, the map separates the skier's torso and arms from the snow and shows the slope receding toward the ridge.

\emph{Glass and reflections.}
In example~47, the outlines and stems of the two glasses remain distinct against the restaurant interior. The map places both glasses behind the plate. In example~46, the horse and carriage have clear silhouettes, down to the rims of the wheels. Their reflection in the water follows the depth gradient of the foreground. The map thus assigns different depths to the carriage and its reflected image.

\section{Discussion and Future Work}
\label{sec:limits}
\subsection{Applications of Relative Depth}
Foreground selection and background blur rely on both object outlines and the ordering of surfaces. For example, a depth threshold can separate the aircraft from the sky in example~4, while a gradual change in blur can convey the recession of the beach in example~23. For image-based parallax, the relative scores can guide how far to shift each region. A separate reconstruction step must fill areas revealed by the change in viewpoint.

The per-image normalization in~\eqref{eq:invariance} preserves depth order. Converting scores to meters requires independent calibration. For video, changes in the visible depth range can shift the score of a stationary object between frames. A useful next test would track corresponding points across frames to measure this variation. For transparent objects, a single score describes one depth at each pixel. Evaluating the visible surface and the scene behind it separately would require a reference for each layer.

\subsection{Independent Geometric Evaluation}
A controlled test must exclude duplicate photographs and all scenes used for training or validation.

For an independent reference $Q^*$ in the same depth direction, raw score error and error after alignment answer different questions. The former tests the predicted numerical range. The latter measures agreement in shape after fitting scale and offset. For valid pixels $\Omega^*$, one possible alignment is
\begin{equation}
 (a^*,b^*)=\arg\min_{a\geq0,\,b}
 \sum_{i\in\Omega^*}(a\hat q_i+b-q_i^*)^2.
\end{equation}
The nonnegative constraint prevents a reversal of predicted order. A fit with $a^*=0$ collapses to a constant and should be flagged separately. Alignment uses the reference at evaluation time and cannot supply metric calibration for an unseen image.

\subsection{Proposed Boundary Evaluation}
To evaluate the visual preference for DINOv2, the reference contours must come from depth discontinuities. A texture edge alone provides no evidence of an occlusion. I propose extracting thin boundaries from depth gradients at a common resolution, excluding neighborhoods that intersect invalid reference pixels. The gradient threshold, thinning procedure, and pixel tolerance $\tau$ would be fixed before comparing models.

Let $E_p$ and $E_r$ denote the predicted and reference boundary sets, respectively. Write $\operatorname{dist}(p,E)$ for the Euclidean distance in pixels from $p$ to its closest point in $E$. For nonempty sets, the proposed precision, recall, and harmonic mean are
\begin{align}
P_\tau &= \frac{|\{p\in E_p:\operatorname{dist}(p,E_r)\leq\tau\}|}{|E_p|},\\
R_\tau &= \frac{|\{r\in E_r:\operatorname{dist}(r,E_p)\leq\tau\}|}{|E_r|},\\
F_{1,\tau} &= \frac{2P_\tau R_\tau}{P_\tau+R_\tau}.
\end{align}
Precision measures the fraction of predicted boundary pixels near a reference edge. Recall reverses the direction of the query. Each pixel is evaluated independently, so several nearby pixels can share the same nearest neighbor. Thinning limits the influence of edge thickness. When neither set has a match, the score is zero. Pairs with exactly one empty set would also score zero, and pairs with both sets empty would be reported separately. Evaluating several predeclared tolerances would help distinguish displaced edges from missing structures.

\subsection{Controlled Ablations}
A comparison of ordinary skips, spatial gating alone, uniform mixing of the four dilated branches, and full SSDA would separate the contributions of the two attention paths. In particular, fixing $a_{r,c}=1/4$ in~\eqref{eq:mix} preserves the branch convolutions while removing learned scale selection. A separate variant would remove the additive $X_p$ in~\eqref{eq:residual} to test whether the direct path helps retain thin structures.

Testing fusion requires a convolutional baseline, a bottleneck-only variant, and the four projections in~\eqref{eq:fusion}. A loss comparison would remove one term of~\eqref{eq:loss} at a time with the target scale and SSIM range held fixed. To test data diversity, the same architecture could be trained with and without the additional photographic sources under a matched update budget. The evaluation images must be disjoint from all training sources, including the unlabeled photographs used to generate teacher targets.

These comparisons would use the same checkpoint selection rule and report results separately by resolution and illumination. Multiple seeds would quantify optimization variability. For related frames, uncertainty should be estimated across scenes because adjacent frames share geometry. Boundary scores, teacher agreement, and independently measured depth errors answer different questions and should be reported separately. The present results contain no completed controlled ablation or timing benchmark.

\section{Conclusion}
I developed Parallax to recover both the spatial layout of a scene and the fine detail that gives individual objects their shape. The model combines frozen DINOv2 features with a convolutional encoder and uses decoder-conditioned scale-space detail attention to guide reconstruction. Training across more than nine million images brought together measured depth, rendered geometry, and teacher-generated depth for a wide range of real photographs.

Across the indoor and outdoor scenes examined, Parallax produced coherent relative-depth maps in daylight, at night, and in rain. In the backlit waterfront scene, the prediction separates the person from the horizon and captures how the foreground recedes despite strong variations in surface texture. In the railway scene, the map preserves fine overhead lines while keeping the painted markings on the train at the depth of the surrounding surface. The model also places the sky behind the aircraft and traces the contours of its wings and tail.

Glass, reflections, and textured surfaces illustrate why scene context matters. The predictions preserve the outlines of drinking glasses against a visible background and distinguish reflective objects from their surroundings. Taken together, these examples show how Parallax can preserve fine edges while maintaining a consistent sense of depth across surfaces that differ in texture, illumination, and material.

\section{Qualitative Results Gallery}
The following gallery shows the input image on the left and the corresponding depth prediction on the right. Each row contains three input--prediction pairs from the selected DINOv2-based model.


\end{document}